\documentclass[10pt,twocolumn,letterpaper]{article}

\usepackage[pagenumbers]{cvpr}
\usepackage{booktabs}
\usepackage{graphicx}
\usepackage{makecell}
\definecolor{cvprblue}{rgb}{0.21,0.49,0.74}
\usepackage[pagebackref,breaklinks,colorlinks,allcolors=cvprblue]{hyperref}
\usepackage{xspace}
\newcommand{\ours}{\textsc{VideoDelta}\xspace}

\usepackage{xcolor}
\usepackage{booktabs}
\usepackage{graphicx}

\usepackage{cuted}
\usepackage{caption} 
\usepackage{multirow}
\usepackage{color, colortbl}
\usepackage{subcaption}
\usepackage[table]{xcolor}

\usepackage[table]{xcolor}
\usepackage{subcaption}
\usepackage{pifont}
\usepackage{hhline}
\usepackage{placeins}
\usepackage{float}

\newcommand{\videoval}[2]{%
  \mbox{#1%
    \rlap{%
    \kern0.15em 
      \raisebox{-0.3ex}[1pt][1pt]{%
        \fontsize{5.5}{5.5}\selectfont
        \ifdim #2pt<0pt
          \textcolor{red}{#2}%
        \else
          \ifdim #2pt>0pt
            \textcolor{blue}{#2}%
          \else
            \textcolor{gray}{\ensuremath{#2}}%
          \fi
        \fi
      }%
    }%
  }%
}
\usepackage[most]{tcolorbox}
\usepackage{newtxtext}
\usepackage{tcolorbox}
\tcbuselibrary{breakable}

\newtcolorbox{promptbox}[1]{
  breakable,
  title={#1},
  fonttitle=\bfseries\small,
  fontupper=\small,
  colback=black!2,
  colframe=black!25,
  colbacktitle=black!8,
  coltitle=black,
  boxrule=0.4pt,
  arc=1mm,
  left=2mm, right=2mm,
  top=1mm, bottom=1mm,
  before upper={%
    \raggedright
    \setlength{\parskip}{0.4em}%
  }
}
\def\confName{CVPR}
\def\confYear{2027}

\title{VideoDelta: Benchmarking Fine-Grained Visual Change Understanding \\at Subsecond Timescales}

\author{
\normalfont
Kuniaki Saito\textsuperscript{1} \quad
Risa Shinoda\textsuperscript{2} \quad
Yoichi Sato\textsuperscript{2} \\
\textsuperscript{1}OMRON SINIC X \quad
\textsuperscript{2}The University of Tokyo \quad
}

\begin{document}
\maketitle
\captionsetup{hypcap=false}

\begin{strip}
\centering
\includegraphics[width=\textwidth]{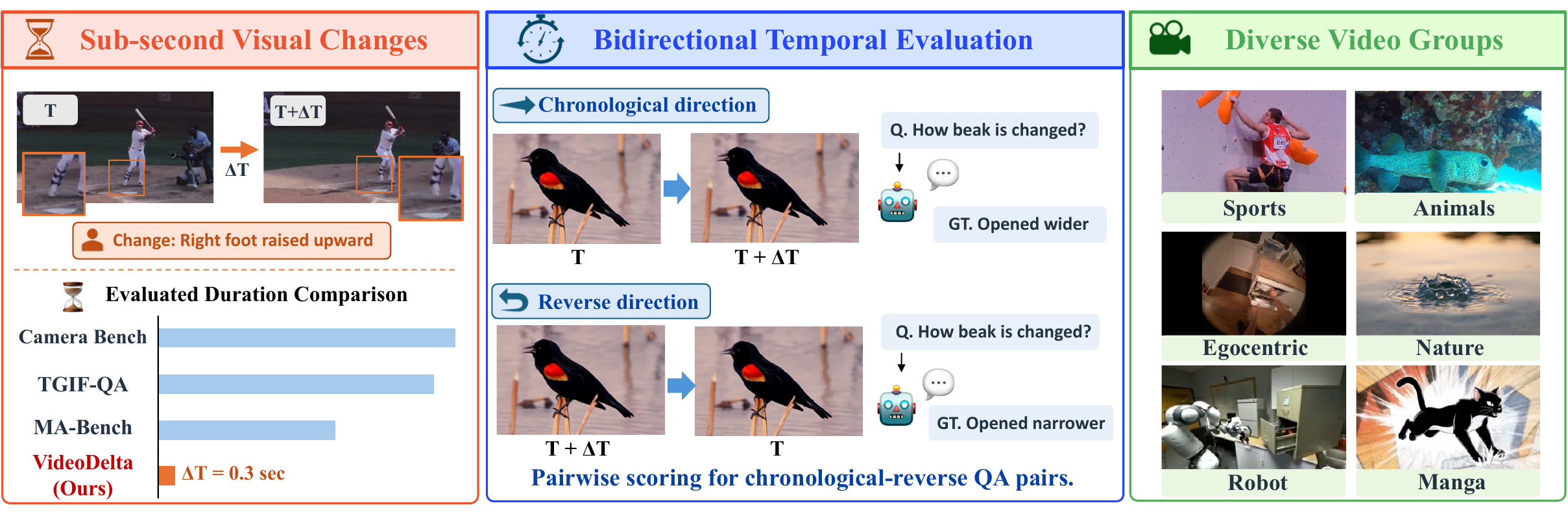}
\vspace{-7mm}
\captionof{figure}{
Overview of \ours, a benchmark for understanding visual changes over subsecond intervals.
\textbf{Left:} Human-annotated change descriptions are used to construct QA pairs (top), targeting substantially shorter temporal intervals than existing benchmarks (bottom).
\textbf{Middle:} Paired chronological and reverse questions assess the same change in both temporal directions, mitigating the influence of temporal-direction biases on evaluation.
\textbf{Right:} Diverse video groups enable evaluation across various visual transitions.}
 \label{fig:teaser}
\end{strip}

\begin{abstract}
Understanding how actions and events unfold requires perceiving the fine-grained visual transitions that constitute them.
Existing video benchmarks, however, largely assess semantic events or motion over longer temporal windows.
We introduce \ours, a benchmark for understanding what changes and how it changes across diverse video groups, typically over subsecond intervals.
To reduce the influence of temporal-direction biases on evaluation, we pair chronological and reverse-chronological questions about the same transition and require both answers to be correct.
Our evaluation reveals three key findings about the limitations of vision-language models (VLMs) in understanding fine-grained visual transitions.
First, many models are substantially less accurate at understanding transitions from video than from images showing the transition endpoints.
Second, models are less accurate when interpreting transitions in reverse chronological order.
Third, our analysis links this asymmetry to preferences for specific directional words, which may be amplified by visual input or reflect existing linguistic preferences.
These findings highlight persistent challenges in fine-grained visual transition understanding and establish \ours as a testbed for evaluating temporal perception.
\end{abstract}    
\section{Introduction}
\label{sec:intro}
Vision-language models (VLMs) have improved their ability to understand visual content across diverse tasks~\cite{radford2021clip,li2022blip,li2023blip2,liu2023llava,qwen35blog,chen2024internvl, wang2025internvl3_5}. An important challenge for these models is understanding videos, where visual information evolves over time. Detailed video understanding could enable applications ranging from automatically assessing human activities~\cite{doughty2018s,xu2022finediving} to closely monitoring changes in natural phenomena~\cite{dewangan2022figlib}. The ability to perceive fine-grained visual changes over time is important for these applications. Semantically meaningful actions and events, such as throwing, cutting, or breaking, unfold through a succession of physical state transitions involving the positions, configurations, and interactions of bodies and objects. During a throw, for example, the elbow extends, the wrist rotates, and the object leaves the hand. Capturing these transitions is essential for characterizing how an action or event unfolds, beyond identifying its overall semantic category of throwing a ball. Because they can occur within a fraction of a second, evaluating this ability requires sufficient temporal resolution to distinguish the underlying physical dynamics.

However, existing benchmarks provide limited coverage of fine-grained visual changes that unfold within a fraction of a second across diverse video domains. General video understanding benchmarks largely assess the recognition of action and event categories, such as throwing or cutting, and the temporal ordering of distinct events~\cite{fu2025video,ning2025video}, rather than how the visual state of a particular object or body part changes over time. Even benchmarks targeting fine-grained motion primarily emphasize the semantic interpretation of actions and events, rather than explicitly evaluating the small visual changes through which they unfold~\cite{hong2025motionbench,cai2024temporalbench}. Recent efforts have also explored micro-action understanding~\cite{li2026ma}, but focus on human actions in relatively simple scenes. These efforts leave open whether models can reliably perceive small visual changes within a fraction of a second across diverse subjects and environments. 

To address this gap, we introduce \ours, a benchmark for fine-grained visual change understanding with three key features. 
First, it targets subtle physical changes between closely spaced observations (Fig.~\ref{fig:teaser} left), probing whether models can perceive fine-grained state transitions for typically subsecond windows\footnote{In most cases, the targeted fine-grained changes occur within subsecond windows. Longer windows are used when the amount of change would otherwise be too small to discern.}. Second, it asks what changes and how—for example, which body part moves and in which direction—rather than merely identifying an action or event category (See examples in Fig.~\ref{fig:teaser}). Third, \ours pairs chronological and reverse chronological questions about the same change and requires both answers to be correct, evaluating understanding in both temporal directions (Fig.~\ref{fig:teaser} middle). Finally, the benchmark spans seven video domains, each containing at least 700 chronological--reverse QA pairs, providing broad coverage for evaluating fine-grained visual change understanding across diverse scenes (Fig.~\ref{fig:teaser} right).

By conducting a systematic analysis of VLM performance with this benchmark, we uncover several limitations in fine-grained visual transition understanding. First, VLM performance is highly sensitive to input format: presenting the start and end frames side by side yields substantially higher accuracy than providing the corresponding video. Second, VLMs exhibit a temporal-direction bias, struggling to answer questions about changes in the reverse chronological direction. Accuracy is markedly higher in the chronological direction than in the reverse direction. Third, VLMs show a preference for particular directional words in answer choices, favoring “forward” over “backward” and “right” over “left,” regardless of the correct answer.

\begin{table}[t]
    \centering
    \caption{\small
        Comparison with existing video QA benchmarks.
\emph{Eval. Length} denotes the duration of the temporal
interval evaluated by each benchmark.
\emph{Paired C/R} indicates whether evaluation requires
correct answers in both chronological and reverse directions
for the same visual transition.
    }
    \label{tab:benchmark_comparison}    
    \setlength{\tabcolsep}{3.5pt}
    \resizebox{0.48\textwidth}{!}{
    \scriptsize
    \begin{tabular}{l r cc c c}
        \toprule
        \textbf{Benchmark}
        & \textbf{\#Videos}        
        & \textbf{Eval. Length}
        & \textbf{Domain}
        & \textbf{Perception Target}
        & \makecell{\textbf{Paired}\\\textbf{C/R}} \\
        \midrule

        MVBench~\cite{li2024mvbench}
        & 3,641
        & 16s  
        &General & 	General understanding
        &\ding{56} \\
        TempCompass~\cite{liu-etal-2024-tempcompass} & 410& 0s to 30s & General & General Temporal understanding & \ding{56} \\
        Video-MME~\cite{fu2025video}
        & 900
        & 1,018s
        & General &	General understanding
        & \ding{56} \\             

        LVBench~\cite{wang2025lvbench}
        & 103
        & 4,101s
        &General
        &Long-video
        &  \ding{56}\\
        CameraBench\cite{lin2026towards}&3,381&5.7s& General& Camera Motion& \ding{56}\\                MotionBench~\cite{hong2025motionbench}
        & 5,385
        & 0s to 40s       
        & General & Fine-grained motion
        &  \ding{56}\\
        FAVOR-Bench~\cite{tu2026favor} & 1,776 & 20s & General & 	Fine-grained motion& \ding{56} \\
        TGIF-QA~\cite{jang2017tgif} & 72K & 3s&General&	Repetition / semantic transition& \ding{56}\\
        MA-bench\cite{li2026ma} & 1000 &2.1s& Human& Micro Action& \ding{56} \\        
        \midrule
        \textbf{\ours}
        & \textbf{2,786}        
        & \textbf{0.3s}
        & \textbf{General} & \textbf{Fine-grained Transition}
        & \textbf{\checkmark} \\

        \bottomrule
    \end{tabular}
    }
\end{table}

\section{Related Work}
\paragraph{Video understanding benchmarks.}
Existing video QA benchmarks assess temporal understanding across a broad range of video durations. Table~\ref{tab:benchmark_comparison} compares the characteristics of different benchmarks to measure video perception. MVBench~\cite{li2024mvbench} evaluates diverse video understanding tasks, while Video-MME~\cite{fu2025video} and LVBench~\cite{wang2025lvbench} extend evaluation to longer temporal contexts. TGIF-QA~\cite{jang2017tgif} includes questions about repetition and state transitions. TemporalBench~\cite{cai2024temporalbench} evaluates fine-grained temporal details such as action frequency and event order, while TempCompass~\cite{liu-etal-2024-tempcompass} assesses motion direction, speed, and attribute changes. More recent benchmarks examine motion in greater detail: MotionBench~\cite{hong2025motionbench} and FAVOR-Bench~\cite{tu2026favor} evaluate fine-grained motion perception, CameraBench~\cite{lin2026towards} focuses on camera motion, and MA-Bench~\cite{li2026ma} addresses subtle human micro-actions. MA-52~\cite{guo2024benchmarking}, MMA-52~\cite{mmad}, and MMA-82~\cite{hao2026newmultidomainbenchmarkmicroaction} focus on closed-set categories of human micro-actions. However, these benchmarks generally ask about motions or events over a video segment, rather than systematically testing what changes between two nearby observations. To our knowledge, no existing general-purpose benchmark is dedicated to understanding fine-grained changes over subsecond intervals across diverse domains. \ours fills this gap by grounding each question in a short interval between a specified start and end observation. It covers changes involving people, animals, and other moving subjects in both real and virtual videos. TempCompass~\cite{liu-etal-2024-tempcompass} also uses reversed videos, but evaluates questions individually without requiring correct answers in both temporal directions. In \ours, each transition is queried in both chronological and reverse directions, allowing us to evaluate temporal consistency for the same underlying change. 

\paragraph{Change captioning and action progression.}
Image change captioning describes visual differences between a pair of images~\cite{park2019robust,hosseinzadeh2021image}. 
While these approaches capture visual differences, they do not specifically benchmark fine-grained transitions over videos. More closely related, Progress-Aware Video Frame Captioning~\cite{xue2025progress} generates frame-level descriptions that reflect how an action progresses. Its FrameCapEval benchmark samples frames at 1 FPS and assesses the resulting captions through progression detection and caption matching. In contrast, \ours uses subsecond intervals and directly tests whether a model can identify a specific fine-grained change through human-validated question-answer pairs.


\begin{figure}[t]
    \centering
    \includegraphics[width=0.48\textwidth]{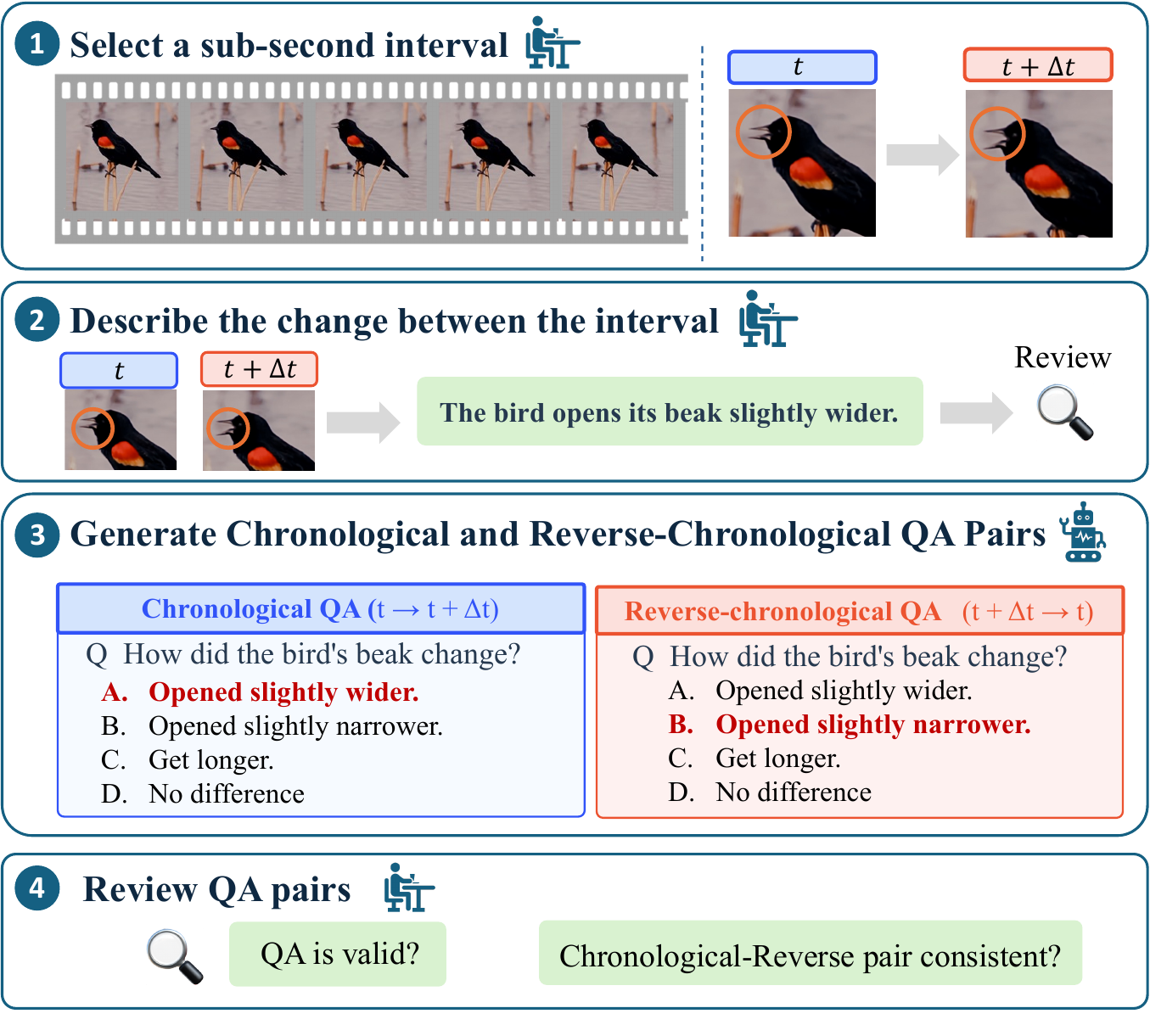}
    \vspace{-7mm}
    \caption{\small \textbf{Overview of the annotation.}
        (1) Annotators select two nearby frames from a video.
        (2) They describe the visual change between the selected frames.
        (3) We feed the description to an LLM to generate chronological and reverse question-answer pairs about the change.
        (4) Each QA is checked for answerability and answer validity;
        the pair is then checked for temporal consistency. 
    }
    \label{fig:annotation_pipeline}
\end{figure}

\section{\ours: Benchmarking Visual Changes over Subsecond Intervals}
\label{sec:benchmark}

We design \ours to evaluate whether VLMs can perceive the fine-grained visual changes that constitute actions and events. Our design follows three requirements. First, questions should target individual changes within an action or event, allowing us to assess whether models understand its constituent details beyond recognizing it as a whole. Second, these changes should generally occur over short, subsecond intervals, requiring models to distinguish subtle differences between nearby moments. Third, the benchmark should cover diverse subjects and scenes, enabling evaluation across diverse transitions.

Our evaluation protocol follows two additional requirements. To support diverse VLMs, we design each question to be evaluated with either a pair of frames or the corresponding video clip. This provides a common task for image-based and video-based models and allows us to examine how their ability to perceive subtle changes depends on the input format. To assess the influence of temporal priors, we construct paired questions about the same change in chronological and reverse temporal directions. Evaluating both directions allows us to examine whether models consistently interpret the visual evidence when the temporal direction is reversed. The following subsections describe the video sources, annotation pipeline, and dataset properties.

\label{sec:dataset}
\begin{figure}[t]
    \centering
    \includegraphics[width=0.5\textwidth]{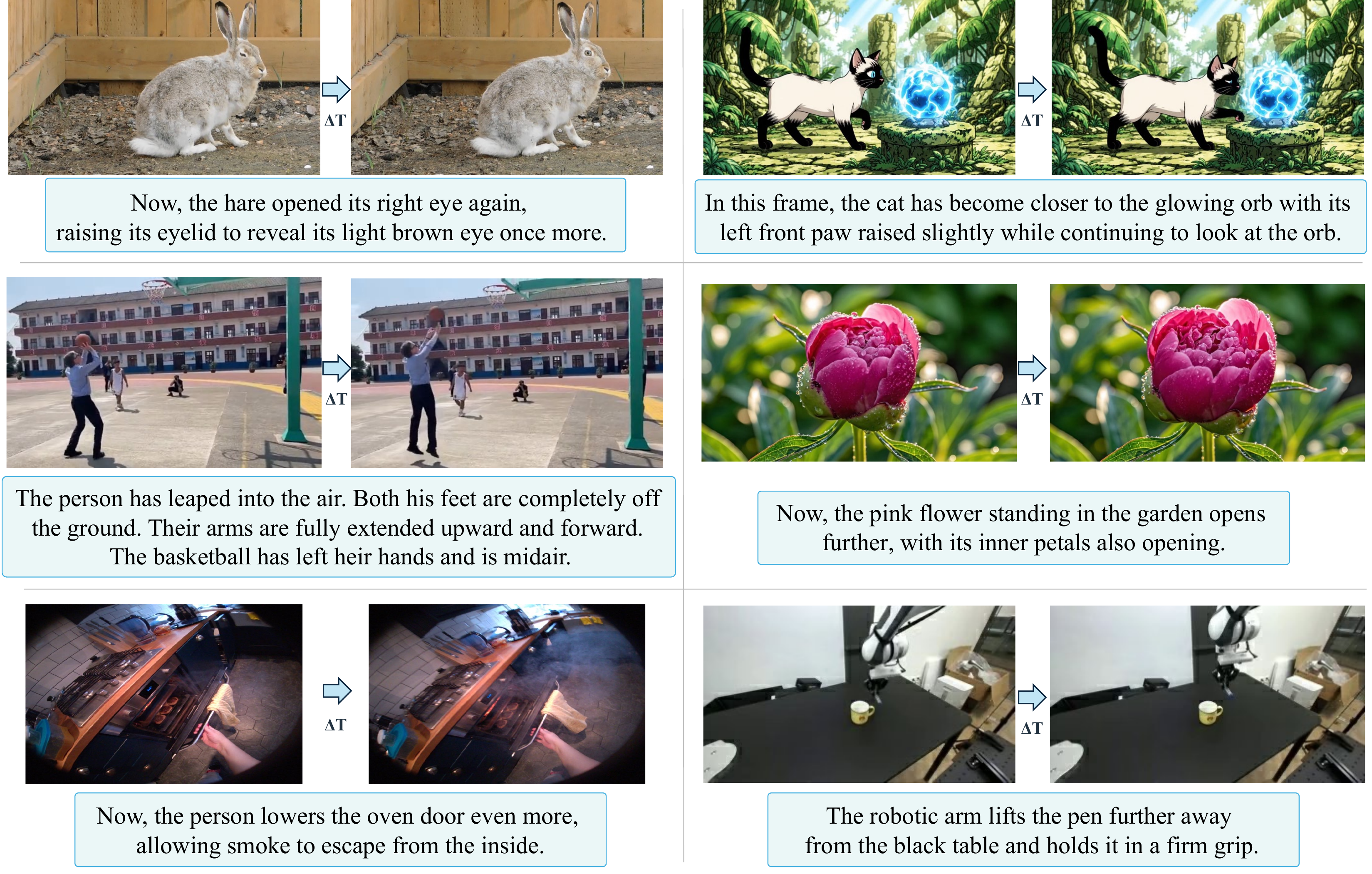}
    \vspace{-5mm}
    \caption{
    Examples of chosen frames and change descriptions. Since the interval is short, the descriptions often refer to the physical changes happening between the frames. 
    }
    \label{fig:ex_interval_description}
\end{figure}
\begin{figure*}[t]
    \centering
  \includegraphics[width=\textwidth]{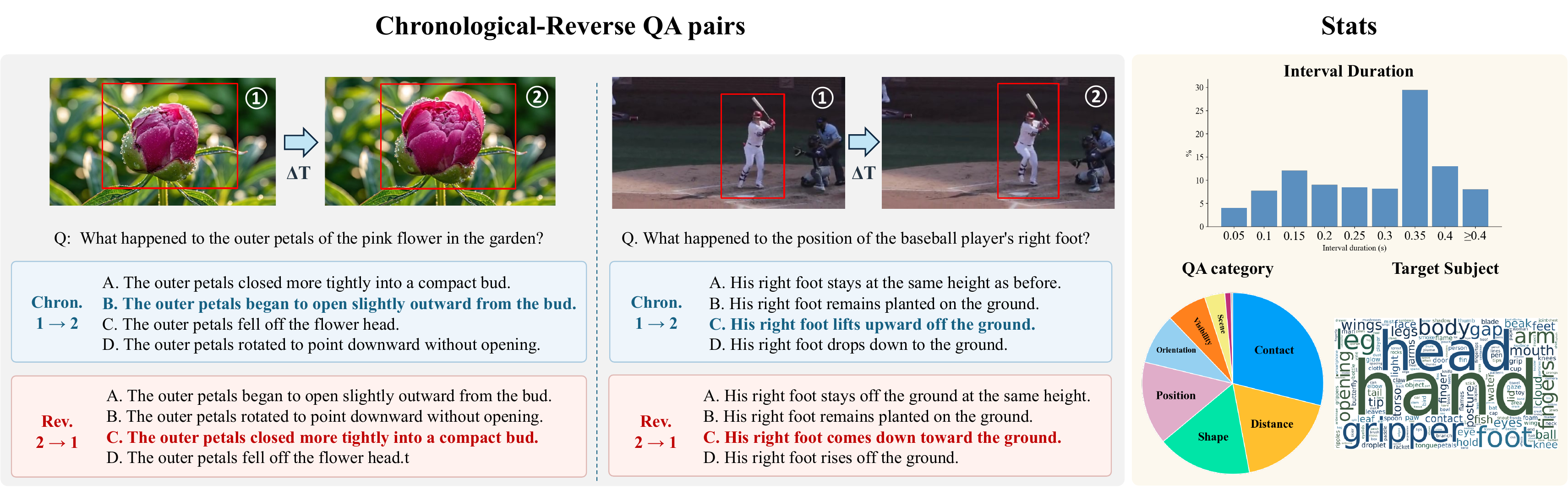}
  \vspace{-7mm}
    \caption{
        Left: QA examples from \ours. Right: Interval duration, QA categories, and target subject in \ours.
    }
    \label{fig:ex_qa_stats}
\end{figure*}

\subsection{Video Collection and Grouping}
We construct \ours from approximately 3,000 videos to capture fine-grained visual changes across diverse subjects, viewpoints, and visual styles. For collection and evaluation, we organize the videos into seven groups: General Human Activities, Sports, Egocentric, Robot, Animal, Manga, and Nature. These groups capture complementary aspects of video diversity rather than forming a mutually exclusive semantic taxonomy. For example, Sports emphasizes a specific type of human activity, whereas Egocentric emphasizes the first-person viewpoint. We collect general human activity videos from Kinetics~\cite{kay2017kinetics}, egocentric videos from Egolife~\cite{yang2025egolifeegocentriclifeassistant}, HD-EPIC~\cite{perrett2025hd}, and Assembly101~\cite{sener2022assembly101}, and robot videos from DROID~\cite{khazatsky2024droid}. We additionally collect animal and sports videos from the internet and use Gemini to generate videos for the Manga and Nature groups. Together, these groups allow us to assess fine-grained visual change understanding across varied visual contexts. Further details of video collection are provided in the appendix.


\subsection{Annotation Pipeline}
\label{sec:annotation}
All annotations are created and verified by trained human annotators, where QAs are generated by an LLM.  
The annotation pipeline consists of five steps.
Fig.~\ref{fig:annotation_pipeline} summarizes the pipeline in four stages, combining steps (ii) and (iii) into a single stage.

\noindent\textbf{(i) Frame selection.}
Annotators are shown a video and instructed to choose short intervals that capture subtle changes. As a general guideline, gaps of 0.5 seconds or longer are considered too large, although the appropriate spacing depends on the video. To streamline annotation, each annotator selects three temporally ordered frames in close succession, yielding two intervals, and subsequently describes the changes in both intervals. Annotators must ensure that the intervening frames do not show changes that contradict their descriptions. For example, an interval described as a subject turning farther to the right should not contain an intermediate turn to the left.

\noindent\textbf{(ii) Describe changes between frames.}
The same annotator who selects the frames describes the scene in the initial frame to provide context, then writes natural-language descriptions of the visual changes in each interval. These descriptions must be consistent with both the selected frames and the intervening video. Because multiple changes may occur within an interval, annotators describe several distinct changes when applicable. Descriptions are shown in Fig.~\ref{fig:ex_interval_description}. 

\noindent\textbf{(iii) Review description and quality control.}
Frame selection and change description are performed jointly as a single task by one trained annotator for each video. Each resulting annotation is checked by one reviewer. As an additional quality-control step, we randomly sample and audit annotations reviewed by each reviewer to monitor annotation quality and consistency across reviewers.

\noindent\textbf{(iv) Chronological and reverse QA generation with an LLM.} We use GPT-5 to generate four-choice QAs from the change descriptions. For each distinct change, the prompt instructs the model to produce a chronological QA and a corresponding reverse QA that ask about the same change in opposite temporal directions. When a description supports multiple QAs, the model is instructed to generate all of them in a single pass.
    
\noindent\textbf{(v) Human verification.} Trained annotators review the generated QAs and their source descriptions. They check whether each QA is valid for the corresponding interval, whether its chronological and reverse versions form a consistent pair, and whether the original change description accurately reflects the video. They also assess the difficulty of answering each QA. Finally, each QA is assigned to three annotators, and we retain QA pairs for which at least two annotators agree with the answers generated in step (iv).


\subsection{Benchmark Overview}
\label{sec}

\noindent\textbf{Stats.}
The benchmark contains 7,161 validated chronological--reverse QA pairs, corresponding to 14,322 individual QAs, drawn from 7 video groups, wherein each group contains at least 700 pairs. 

\noindent\textbf{Intervals.}
The interval between the selected frames is approximately 0.29 seconds on average, with many intervals shorter than 0.3 seconds (See the right of Fig.~\ref{fig:ex_qa_stats}). These short intervals reflect the benchmark's focus on subtle changes over brief temporal windows.
The average interval value of each video domain ranges from 0.26 to 0.37 seconds.

\begin{table*}[t!]
    \centering
    \caption{\small
        Benchmark results on \ours under image and video input settings.
        Image input consists of the two selected frames concatenated horizontally,
        while video input consists of the corresponding video segment sampled at 8 FPS.
        Params denotes the number of model parameters.
        Group-wise results are reported as paired accuracy (Both),
        which requires both chronological and reverse answers to be correct.
        Random guessing yields an accuracy of 6.25\%.
        All accuracy values are percentages.
        Underlined values indicate the second-best image-input results;
        the best results are bold in the group-wise columns.        
    }
    \label{tab:main_results}

    \begingroup
    \newcommand{\videoavg}[2]{%
        \textbf{#1}%
        \makebox[0pt][l]{%
            \raisebox{-0.5ex}{%
                \scriptsize\,%
                \ifdim#2pt<0pt
                    \textcolor{red!75!black}{#2}%
                \else
                    \textcolor{blue!80!black}{#2}%
                \fi
            }%
        }%
    }

    \scriptsize
    \setlength{\tabcolsep}{4pt}
    \renewcommand{\arraystretch}{1.15}

    \resizebox{0.92\textwidth}{!}{%
    \begin{tabular}{
        @{}lcc
        *{7}{c}
        >{\columncolor{blue!8}\centering\arraybackslash}p{6em}
        @{}
    }
        \toprule
        & & &
        \multicolumn{7}{c}{\textbf{Video Group (Both \%)}}
        & \multicolumn{1}{c}{} \\
        \cmidrule(lr){4-10}
        \textbf{Model}
        & \textbf{Params}
        & \textbf{Input}
        & \textbf{Egocentric}
        & \textbf{Sports}
        & \textbf{Kinetics}
        & \textbf{Animal}
        & \textbf{Robot}
        & \textbf{Manga}
        & \textbf{Nature}
        & \textbf{Avg.} \\
        \midrule

        Llama-4~\cite{llama4}
        & 108B & Image
        & 27.8 & 38.1 & 34.2 & 27.8 & 10.7 & 46.5 & 31.3
        & \textbf{30.9} \\
        \arrayrulecolor{black!25}\hline\arrayrulecolor{black}

        \multirow{2}{*}{InternVL3~\cite{zhu2025internvl3}}
        & \multirow{2}{*}{38B} & Image
        & 40.3 & 47.2 & 42.6 & 36.8 & 14.0 & 52.9 & 35.3
        & \textbf{38.4} \\
        & & Video
        & 27.1 & 35.2 & 26.9 & 22.7 & 3.9 & 34.4 & 13.9
        & \videoavg{23.4}{-15.0} \\
        \arrayrulecolor{black!25}\hline\arrayrulecolor{black}

        \multirow{2}{*}{InternVL3.5~\cite{wang2025internvl3_5}}
        & \multirow{2}{*}{38B} & Image
        & 31.3 & 39.6 & 36.2 & 29.5 & 9.1 & 45.3 & 25.5
        & \textbf{30.9} \\
        & & Video
        & 26.6 & 30.8 & 25.6 & 19.5 & 5.4 & 29.8 & 12.2
        & \videoavg{21.4}{-9.5} \\
        \arrayrulecolor{black!25}\hline\arrayrulecolor{black}

        \multirow{4}{*}{Qwen3~\cite{bai2025qwen3}}
        & \multirow{2}{*}{8B} & Image
        & 29.4 & 38.6 & 35.7 & 36.9 & 15.2 & 49.9 & 29.4
        & \textbf{33.6} \\
        & & Video
        & 21.6 & 25.3 & 22.8 & 19.1 & 13.4 & 29.4 & 15.6
        & \videoavg{21.0}{-12.6} \\
        \arrayrulecolor{black!25}\hhline{~----------}\arrayrulecolor{black}
        & \multirow{2}{*}{32B} & Image
        & 41.9 & 45.0 & 44.0 & 41.8 & 16.9 & 58.3 & 36.7
        & \textbf{40.7} \\
        & & Video
        & 26.0 & 27.5 & 27.3 & 24.0 & 17.8 & 33.1 & 14.3
        & \videoavg{24.3}{-16.4} \\
        \arrayrulecolor{black!25}\hline\arrayrulecolor{black}

        \multirow{6}{*}{Qwen3.5~\cite{qwen35blog}}
        & \multirow{2}{*}{9B} & Image
        & 41.4 & 42.1 & 42.2 & 38.7 & 20.9 & 55.8 & 35.0
        & \textbf{39.4} \\
        & & Video
        & 33.0 & 34.8 & 32.4 & 27.6 & 19.9 & 39.4 & 23.1
        & \videoavg{30.0}{-9.4} \\
        \arrayrulecolor{black!25}\hhline{~----------}\arrayrulecolor{black}
        & \multirow{2}{*}{27B} & Image
        & \underline{58.1} & 52.3 & 55.9 & 50.1
        & \underline{26.9} & \underline{68.2} & 40.3
        & \textbf{\underline{50.3}} \\
        & & Video
        & 37.0 & 39.5 & 37.9 & 33.9 & 20.1 & 47.6 & 25.3
        & \videoavg{34.5}{-15.8} \\
        \arrayrulecolor{black!25}\hhline{~----------}\arrayrulecolor{black}
        & \multirow{2}{*}{35B} & Image
        & 51.0 & 48.8 & 49.5 & 46.0 & 23.6 & 65.1 & 42.7
        & \textbf{46.7} \\
        & & Video
        & 36.4 & 37.9 & 36.9 & 29.4 & 22.2 & 41.8 & 22.8
        & \videoavg{32.5}{-14.2} \\
        \arrayrulecolor{black!25}\hline\arrayrulecolor{black}

        \multirow{2}{*}{GPT-5}
        & \multirow{2}{*}{NA} & Image
        & 35.7 & 47.2 & 42.9 & 37.6 & 15.0 & 55.3 & 37.3
        & \textbf{38.7} \\
        & & Video
        & 46.9 & 40.8 & 40.8 & 39.2 & 18.3 & 55.1 & 32.1
        & \videoavg{39.0}{+0.3} \\
        \arrayrulecolor{black!25}\hline\arrayrulecolor{black}

        \multirow{2}{*}{GPT-5.5}
        & \multirow{2}{*}{NA} & Image
        & 47.6 & \underline{57.8} & \underline{56.2}
        & 35.4 & 18.7 & 62.5 & 40.0
        & \textbf{45.5} \\
        & & Video
        & 52.3 & 50.7 & 54.4 & 46.7 & 15.2 & 62.5 & 38.7
        & \videoavg{45.8}{+0.3} \\
        \arrayrulecolor{black!25}\hline\arrayrulecolor{black}

        \multirow{2}{*}{Gemini-3.1-Flash}
        & \multirow{2}{*}{NA} & Image
        & 55.8 & 56.7 & 55.5 & \underline{51.5}
        & 23.0 & 64.5 & \underline{43.4}
        & \textbf{50.0} \\
        & & Video
        & 35.5 & 35.8 & 32.6 & 30.7 & 10.7 & 42.8 & 21.3
        & \videoavg{29.9}{-20.1} \\
        \arrayrulecolor{black!25}\hline\arrayrulecolor{black}

        \multirow{2}{*}{Gemini-3.1-Pro}
        & \multirow{2}{*}{NA} & Image
        & \textbf{66.4} & \textbf{59.0} & \textbf{61.5}
        & \textbf{60.3} & \textbf{31.8} & \textbf{69.1}
        & \textbf{54.8}
        & \textbf{57.6} \\
        & & Video
        & 48.9 & 47.1 & 48.6 & 45.9 & 16.6 & 56.6 & 35.6
        & \videoavg{42.7}{-14.9} \\
        \arrayrulecolor{black!25}\hline\arrayrulecolor{black}

        VideoLLaMA3~\cite{zhang2025videollama}
        & 7B & Video
        & 16.2 & 20.3 & 16.9 & 18.2 & 12.4 & 24.1 & 10.8
        & \textbf{17.0} \\

        \hline
        \rowcolor{gray!8}
        \multicolumn{11}{l}{
            \textit{\textbf{Text-only and human reference scores}}
        } \\
        \arrayrulecolor{black!25}\hline\arrayrulecolor{black}

        Text Only (Qwen3.5)
        & 27B & Text
        & 27.1 & 32.9 & 29.4 & 28.9 & 20.8 & 31.5 & 18.3
        & \textbf{27.0} \\
        \arrayrulecolor{black!25}\hline\arrayrulecolor{black}

        Human
        & NA & Video
        & 89.5 & 87.2 & 88.7 & 86.7 & 90.9 & 90.0 & 88.0
        & \textbf{88.7} \\
        \bottomrule
    \end{tabular}%
    }
    \endgroup
\end{table*}

\noindent\textbf{QA categories.}
The right of Fig.~\ref{fig:ex_qa_stats} shows the distribution of QA types categorized by an LLM. Since the duration of the video is short, the change often refers to the physical changes, including contact with an object (\emph{Contact}), changes in distance (\emph{Distance}), size or shape (\emph{Shape}), location (\emph{Position}), orientation (\emph{Orientation}), what is visible (\emph{Visibility}), scene (\emph{Scene}), and appearance (\emph{Appearance}). The distribution also shows that the benchmark covers several types of change rather than concentrating on a single category. 

\noindent\textbf{QA subjects.} Since we employ diverse video domains to generate QA data, the subjects are also expected to be diverse. We employ an LLM to categorize the subject of each question as shown in the right of Fig.~\ref{fig:ex_qa_stats}. Since the question asks about subtle changes, the subject is often a part of a moving object or a human body. Then, words such as head and hand occur frequently in the questions. To clarify the subject of the description, annotators also draw a bounding box around the subject of the change.

\noindent\textbf{Difficulty level.}
To support more detailed analysis, trained annotators additionally label whether answering each QA requires careful visual inspection. Approximately 15\% of QA pairs are flagged as requiring careful inspection. 

\noindent\textbf{Examples of QA pairs.}
As shown in the left of Fig.~\ref{fig:ex_qa_stats}, the obtained bidirectional QA pairs ask about the subtle visual transitions between frames.

\section{Experiments}
\label{sec:experiments}
\begin{table*}[t]
    \centering
    \small
    \setlength{\tabcolsep}{3pt}

    \begin{tabular}{@{}c@{\hspace{0.02\textwidth}}
                       c@{\hspace{0.02\textwidth}}c@{}}

        \begin{minipage}[c]{0.29\textwidth}
            \centering
            \resizebox{0.8\linewidth}{!}{%
                \begin{tabular}{lccc}
                    \toprule
                    Model & Chron. & Rev. & Both \\
                    \midrule
                    Qwen3
                        & 71.9 & 55.6 & 40.7 \\
                    Qwen3.5
                        & 77.4 & 61.3 & 50.3 \\
                    GPT-5.5
                        & 73.0 & 57.7 & 45.5 \\
                    Gemini 3.1
                        & 80.3 & 67.0 & 57.6 \\
                    \arrayrulecolor{black!40}
                    \midrule
                    \arrayrulecolor{black}
                    Human
                        & 94.7 & 93.7 & 88.7 \\
                    \bottomrule
                \end{tabular}%
            }
        \end{minipage}
        &
        \begin{minipage}[c]{0.32\textwidth}
            \centering
            \resizebox{0.8\linewidth}{!}{%
                \begin{tabular}{lccc}
                    \toprule
                    Model & Easy & Hard & Avg. \\
                    \midrule
                    Qwen3-32B
                        & 44.4 & 25.7 & 40.7 \\
                    Qwen3.5-27B
                        & 53.5 & 33.3 & 50.3 \\
                    GPT-5
                        & 42.5 & 24.6 & 38.7 \\
                    GPT-5.5
                        & 47.9 & 23.9 & 45.5 \\
                    Gemini 3.1
                        & \textbf{60.2} & \textbf{35.8} & \textbf{57.6} \\
                    \bottomrule
                \end{tabular}%
            }
        \end{minipage}
        &
        \begin{minipage}[c]{0.34\textwidth}
            \centering
            \resizebox{\linewidth}{!}{%
                \begin{tabular}{lcccc}
                    \toprule
                    Model & Input Format & Chron. & Rev. & Both \\
                    \midrule
                    \multirow{6}{*}{Qwen3.5}
                        & Start Image Only
                        & 72.7 & 42.0 & 24.3 \\
                        & End Image Only
                        & 71.6 & 44.9 & 26.9 \\
                        & Horizontal Concat
                        & 77.4 & 61.3 & 50.3 \\
                        & Multi-Images
                        & 76.4 & 60.4 & 49.8 \\
                        & Video,  8 FPS
                        & 71.8 & 47.9 & 34.5 \\
                        & Video, 16 FPS
                        & 70.0 & 49.8 & 36.6 \\
                    \bottomrule
                \end{tabular}%
            }
        \end{minipage}
        \\

        \begin{subtable}[t]{0.30\textwidth}
        \vspace{-3mm}
            \caption{Chronological and reverse performance.}
            \label{tab:forward_backward}
        \end{subtable}
        &
        \begin{subtable}[t]{0.33\textwidth}
         \vspace{-3mm}
            \caption{Accuracy by annotated difficulty.}
            \label{tab:annotated_difficulty}
        \end{subtable}
        &
        \begin{subtable}[t]{0.35\textwidth}
         \vspace{-3mm}
            \caption{Comparison of input formats.}
            \label{tab:image_video_fps}
        \end{subtable}
    \end{tabular}
    \vspace{-3mm}
    \caption{
        Analysis of temporal direction, human-annotated difficulty,
        and input format.
        \textbf{(a):} Chron.\ and Rev.\ denote accuracy in chronological
        and reverse directions, respectively; Both requires both answers
        to be correct.
        \textbf{(b):} Accuracy by human-annotated difficulty.
        Models struggle to correctly answer questions that humans
        judge to be difficult.
        \textbf{(c):} Comparison of visual input formats.
        FPS affects performance with video input, but neither video
        configuration outperforms the two-image input formats.
        All accuracy values are percentages.
    }
    \label{tab:three_analysis}
\end{table*}
We evaluate VLMs on \ours to assess their ability to understand fine-grained temporal changes.
Our experiments study performance across video domains, input modalities, temporal directions, question types, temporal intervals, and human-annotated difficulty levels.

\noindent\textbf{Metrics.}
We report three accuracy metrics: paired accuracy (Both), which counts a pair as correct only when both its chronological and reverse questions are answered correctly, and individual accuracies for chronological (Chron.) and reverse (Rev.) questions. Comparing Chron.\ and Rev.\ accuracies reveals performance asymmetries associated with temporal-direction bias, while Both measures the ability to correctly interpret visual changes in both directions, reducing the benefit of favoring one temporal direction. Random guessing yields an expected accuracy of 6.25\% for Both and 25\% for Chron.\ and Rev.

\noindent\textbf{Input format.}
For image-based evaluation, we concatenate the two selected frames horizontally into a single image, with time progressing from left to right. We use this format by default because it achieves slightly higher accuracy than providing the frames as separate images through the multi-image input option supported by recent VLMs.
For video-based evaluation, we sample the annotated interval at 8 FPS and explicitly include its first and last annotated frames as endpoints. An analysis of the frame sampling rate is provided in Sec.~\ref{sec:analysis}.

\noindent\textbf{Models.}
We evaluate InternVL3~\cite{zhu2025internvl3}, InternVL3.5~\cite{wang2025internvl3_5}, Qwen3~\cite{bai2025qwen3}, Qwen3.5~\cite{qwen35blog}, GPT-5~\cite{singh2025openai}, GPT-5.5~\cite{openai2026gpt55}, Gemini-3.1-Flash, and Gemini-3.1-Pro~\cite{google2026gemini31pro} with both image and video inputs. We additionally evaluate VideoLLaMA3~\cite{zhang2025videollama} as a video-specialized model.

\noindent\textbf{Summary of results.}
Our evaluation reveals the following key observations, which we analyze in detail in Sec.~\ref{sec:analysis}.
\begin{itemize}
    \item \textbf{Substantial gap to human performance.}
    Even the best-performing model achieves only 57.6\% paired accuracy, compared with 88.7\% for humans.

    \item \textbf{Image input outperforms video input.}
    Almost all models perform substantially better with image-based input.

    \item \textbf{Reverse questions help assess visual change understanding.} All models perform better on chronological than reverse questions. Some chronological changes can be anticipated from prior knowledge: moving subjects tend to move forward, and flowers typically open rather than close. Including reverse questions helps reduce reliance on such priors.
    
    \item \textbf{Models exhibit directional word preferences.} Models favor specific directional answers, with preferences amplified by image input or inherited from linguistic bias.

    \item \textbf{Models share similar strengths and weaknesses.}
    Performance patterns are broadly consistent across models: Manga is relatively easy, whereas Robot and Nature are challenging. Contact and Position changes are harder than Visibility and Appearance changes.

    \item \textbf{Shorter intervals and human-judged difficulty remain challenging.}
    Accuracy tends to decline over shorter temporal intervals, and questions judged as hard by humans are also difficult for VLMs.
\end{itemize}

\subsection{Overview of Results}
\label{sec:domain_results}
\begin{figure*}[t]
    \centering
     \includegraphics[width=\textwidth]{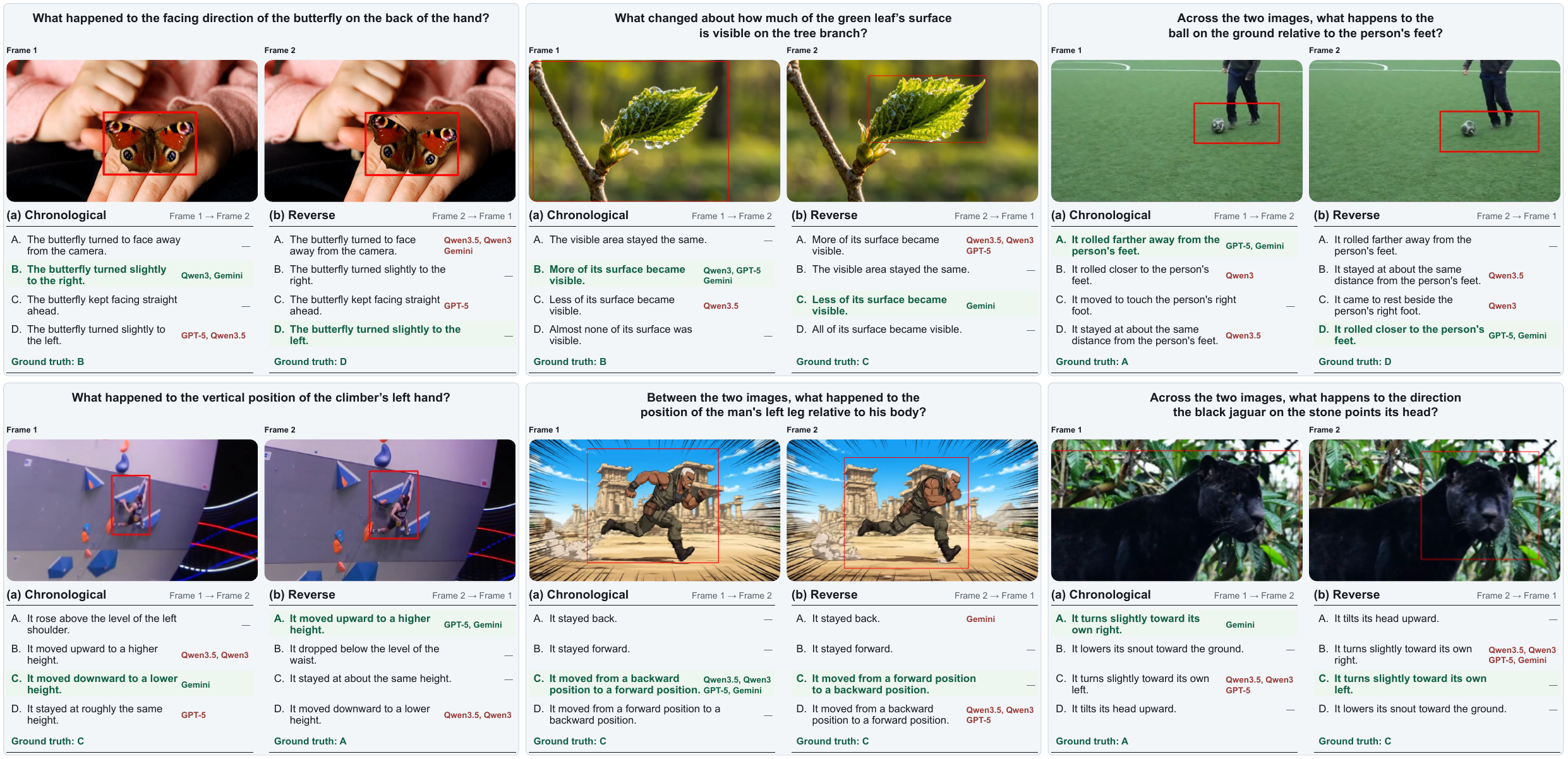}
     \vspace{-5mm}
    \caption{Examples of chronological-reverse QA pairs and models' responses. Note that when asking about the reverse change, we flip the order of the images. We can see that models make mistakes even in the cases where the changes are easily discernible by humans.}
    \label{fig:ex_qa_result}
\end{figure*}

In Table~\ref{tab:main_results}, we evaluate models on the benchmark and report performance in terms of the paired accuracy (Both) separately for each video group. This evaluation measures how well models recognize fine-grained changes occurring in subsecond intervals, across diverse visual contexts. Question-answer examples are presented in Fig.~\ref{fig:ex_qa_result}. In this section, we provide a brief summary of the observations and provide detailed analysis in Sec.~\ref{sec:analysis}.
\begin{figure}[t]
    \centering
\includegraphics[width=0.5\textwidth]{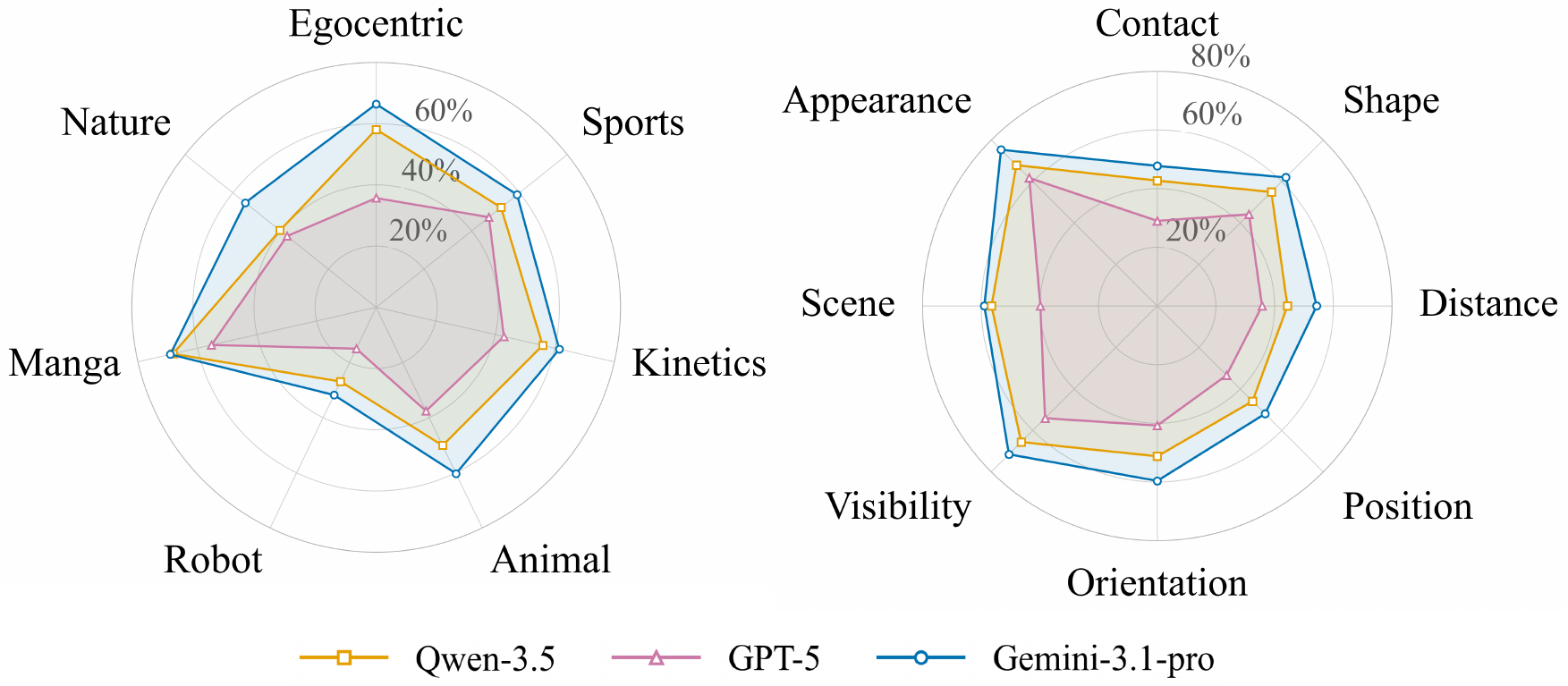}
\vspace{-5mm}
    \caption{\textbf{Left:} Accuracy per video domain. \textbf{Right:} Accuracy per QA category. Models exhibit broadly similar patterns of strengths and weaknesses across categories and domains.}
    \label{fig:radar_video_domain}
\end{figure}

\begin{figure*}[t]
    \centering
    \includegraphics[width=\textwidth]{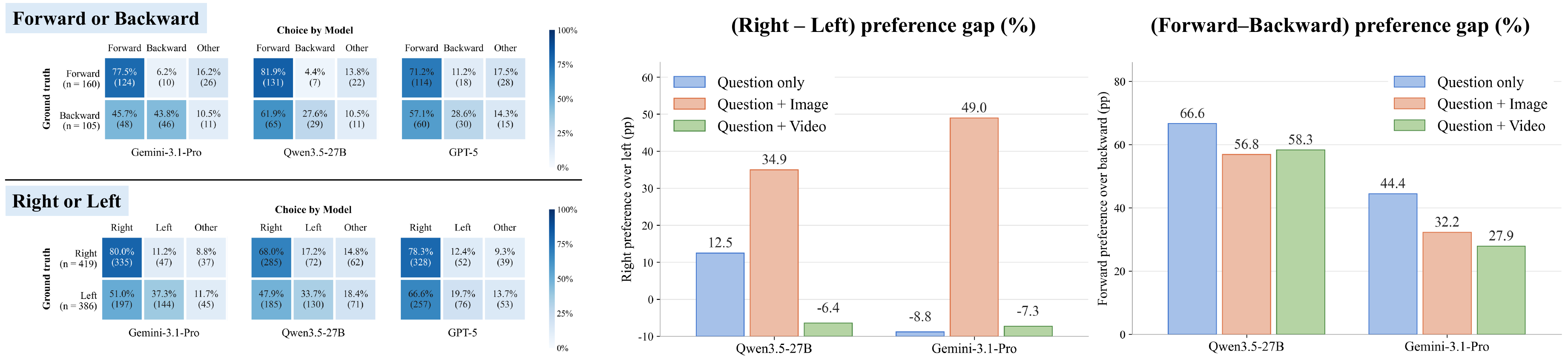}
    \vspace{-7mm}
    \caption{\textbf{Analysis of the temporal bias.} \textbf{Left:} We investigate whether models favor answers describing particular directions of change, (``forward,'' ``backward''), (``right,'' ``left''). For each pair, we compute the proportions of predictions containing each term, conditioned on which term appears in the correct answer. Models favor ``forward'' over ``backward,'' and ``right'' over ``left'' irrespective of the ground-truth. For image input, the start and end frames are concatenated horizontally, with the start frame on the left and the end frame on the right. \textbf{Right:} We study the relationship between the linguistic bias and directional preference. The preference gap is the difference between the probabilities of predicting the two directions, each averaged equally over both ground-truth directions. Positive values indicate a preference for \textit{right} over \textit{left} (or \textit{forward} over \textit{backward}), measured in percentage points.    
    The directional preference gets noticeable by feeding images in case of the ``right vs. left'' while the preference is more noticeable in the language model in case of ``forward vs. backward''. }
    \label{fig:temporal_bias_summary}
\end{figure*}
\noindent\textbf{\ours is a challenging benchmark even for proprietary models.} The accuracy of the best model, Gemini-3.1-Pro, is 57.6\%. Considering that the human score reported at the bottom of the Table~\ref{tab:main_results} is 88.7\%, there is more room for improvement, and this benchmark is challenging for many models.

\noindent\textbf{All models are better in the chronological than in the reverse QA.} Interestingly, the accuracy of the Chron. is much better than that of Rev. as shown in Table~\ref{tab:forward_backward}. This indicates the bias in models, which we provide deeper analysis in the following section. 

\noindent\textbf{Image-based evaluation outperforms video-based evaluation.} Surprisingly, almost all models perform significantly worse when processing video-based inputs. Even the performant models such as Qwen3.5 and Gemini-3 show a large performance decrease. Table~\ref{tab:image_video_fps} indicates that the performance drop happens in both temporal directions. 
As supported by the previous work~\cite{du2026motionsight}, VLMs are not good at capturing the visual difference between frames.

\noindent\textbf{Difficult video groups.} The left of Figure~\ref{fig:radar_video_domain} visualizes performance on each video domain and QA category. In general, all models are better at \textit{Manga} probably because the videos are generated by Gemini, and their changes are often exaggerated and easy to detect. By contrast, the \textit{Robot} is the most challenging, possibly because the robot’s manipulation area is often difficult to see clearly, and many questions require a detailed understanding of spatial relationships, including distance and depth. The \textit{Nature} is also challenging, possibly because repetitive visual patterns in water and vegetation make subtle changes difficult to track. Another possible factor is the emphasis on human-centered content in VLM training data, which may limit their ability to recognize changes in natural scenes.

\noindent\textbf{Difficult QA category.} 
The right of Fig.~\ref{fig:radar_video_domain} indicates that three models exhibit similar performance patterns, with lower accuracy on Contact and Position changes and relatively higher accuracy on Visibility and Appearance changes. This pattern is consistent with the reported difficulties of VLMs in capturing spatial information~\cite{kamath2023s,chen2024spatialvlm}.

\noindent\textbf{Evaluation by human-annotated difficulty.} 
\label{sec:annotated_difficulty}
We assess performance across two difficulty groups, easy or hard, decided by human annotations. These annotations characterize how readily a change can be identified from the selected frames and whether the video is required to answer the question. We report performance for each group under image-based input settings to examine how model performance relates to human judgments of difficulty. Table~\ref{tab:annotated_difficulty} clearly indicates that questions judged as hard by humans are also difficult for VLMs to answer.


\begin{figure}[t]
    \centering
    \includegraphics[width=0.5\textwidth]{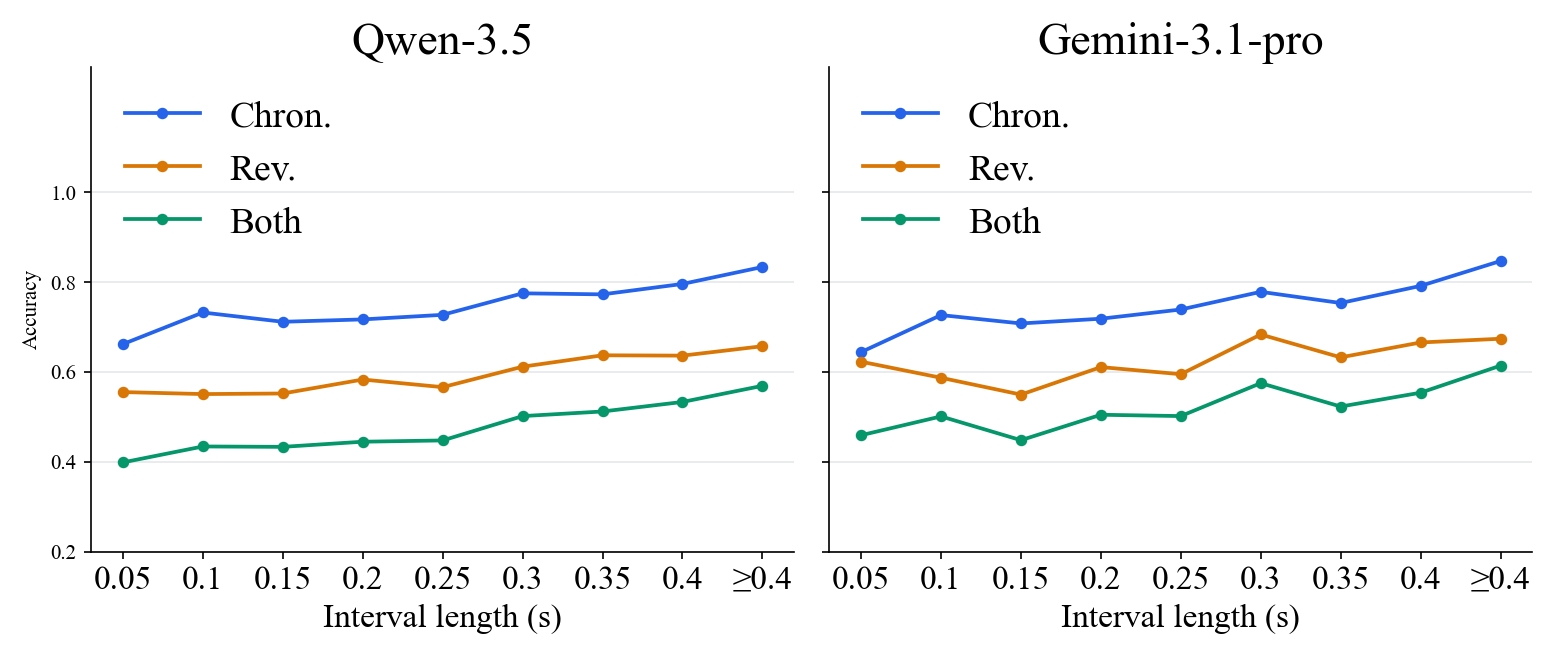}
    \vspace{-7mm}
    \caption{Relationship between the inter-frame interval and accuracy.}   \label{fig:accuracy_vs_interval}
\end{figure}

\subsection{Analysis}
\label{sec:analysis}
\noindent\textbf{Study of the directional preference.} 
\ours contains many questions about visual changes, using words such as ``move,'' ``movement,'' and ``change.'' We investigate whether models favor answers describing particular directions of change. Specifically, we analyze two pairs of directional terms: (``forward,'' ``backward'') and (``right,'' ``left''). For each pair, we compute the proportions of predictions containing each term, conditioned on which term appears in the correct answer. The left of Fig.~\ref{fig:temporal_bias_summary} shows that all three models favor answers containing ``forward'' over those containing ``backward,'' irrespective of the ground truth. One possible explanation is that people, animals, and vehicles often move forward. Such motion may therefore be more prevalent in the training data, leading models to develop a bias toward forward motion. We also observe a preference for ``right'' over ``left,'' providing further evidence of directional preferences in model predictions. Additionally, when prompted to describe the difference between two frames using Qwen3.5-27B, the model generates ``right''  more frequently than ``left'' (1,090 vs. 568 occurrences), indicating a preference for ``right'' in an open-ended generation.

\noindent\textbf{Linguistic bias and directional preference.}
The right of Fig.~\ref{fig:temporal_bias_summary} compares
directional preferences under text-only, image, and video inputs.
For \textit{Right vs. Left}, the preference for \textit{right}
is weak under text-only input but becomes stronger with
horizontally concatenated frames.
This preference diminishes with video input and can even
shift toward \textit{left} with multi-image input,
highlighting its dependence on the input format
(see the appendix for details).
By contrast, for \textit{Forward vs. Backward}, a strong
preference for \textit{forward} is already present under
text-only input and persists when images or videos are provided.
Overall, directional preferences vary across input modalities,
formats, and direction pairs, with visual input amplifying,
attenuating, or even reversing these preferences.

\noindent\textbf{Effect of input format.}
Table~\ref{tab:image_video_fps} studies the effect of the input format. Concatenating the start and end frames horizontally into a single image slightly outperforms providing them as separate images (50.3\% vs.\ 49.8\% Both accuracy). Additional experiments with Qwen3 in the appendix likewise show no advantage for the multi-image input option. Providing only the start or end frame yields above-chance performance but substantially reduces accuracy, suggesting that single-frame cues and prior biases alone are insufficient to reliably identify the changes. Finally, increasing the video sampling rate from 8 to 16 FPS yields only a modest improvement in Both accuracy (34.5\% to 36.6\%), leaving a substantial gap relative to the two-frame image inputs. Chronological accuracy alone can overestimate visual change understanding: Qwen3.5 achieves 72.7\% using only the start frame, compared with 77.4\% using both endpoints. This motivates paired evaluation to reduce reliance on single-frame cues and temporal priors.

\noindent\textbf{Evaluation by interval duration.} We assess the relationship between evaluated intervals and their accuracy in Fig.~\ref{fig:accuracy_vs_interval}. Changes happening in small intervals tend to be visually small and are expected to be hard to perceive. The results support the hypothesis, and both models tend to perform poorly on the shorter interval length. 

\noindent\textbf{Examples of QA responses.} Figure~\ref{fig:ex_qa_result} shows examples of QA responses. We present two concatenated images to VLMs to obtain answers. Note that when asking about the reverse direction, the order of two images is flipped. We can see that many models are making mistakes even when the changes are visually evident. These qualitative examples also demonstrate that current VLMs are poor at perceiving small changes occurring over subsecond intervals.

\section{Conclusion}
\vspace{-3mm}
We introduced \ours, a benchmark for fine-grained visual change understanding across seven video domains. By asking what changes and how between closely spaced observations, typically within subsecond windows, \ours evaluates physical state transitions beyond action and event recognition. Its paired chronological and reverse questions assess whether models can interpret the same change in both temporal directions. Our analysis reveals that VLMs perform substantially better with side-by-side endpoint frames than with video input, achieve lower accuracy on reverse questions, and favor particular directional words regardless of the correct answer. These findings highlight limitations in fine-grained visual change understanding and motivate models that more reliably ground their predictions in observed visual transitions.

\section*{LLM Usage Statement}
We used OpenAI's GPT models primarily for manuscript editing, including grammar correction and improvements to clarity and phrasing, as well as for code generation and debugging. We also used GPT-5 to generate question--answer pairs and Anthropic's Claude to review the manuscript.
\section*{Acknowledgement}
This research was supported by JST PRESTO, Japan, Grant Number JPMJPR2523, and JST K Program, Japan,
Grant Number JPMJKP25V1. This work was partly achieved through the use of SQUID at D3 Center, The University of Osaka. This research was conducted using the Supermicro ARS-111GL-DNHR-LCC and FUJITSU Server PRIMERGY CX2550 M7 (Miyabi) at Joint Center for Advanced High Performance Computing (JCAHPC).

{
    \small
    \bibliographystyle{ieeenat_fullname}
    \bibliography{main}

@String(CVPR= {IEEE Conf. Comput. Vis. Pattern Recog.})

@String(ICCV= {Int. Conf. Comput. Vis.})

@String(NIPS= {Adv. Neural Inform. Process. Syst.})

@String(ICML = {Int. Conf. Machine Learning})

@String(ICLR = {Int. Conf. Learn. Represent.})

@String(ICML  = {ICML})

@String(CVPR  = {CVPR})

@String(ICCV  = {ICCV})

@String(NIPS  = {NeurIPS})

@String(ICLR  = {ICLR})

@misc{openai2026gpt55,
  author       = {{OpenAI}},
  title        = {{GPT-5.5} System Card},
  year         = {2026},
  month        = apr,
  howpublished = {\url{https://openai.com/index/gpt-5-5-system-card/}}
}

@inproceedings{chen2024spatialvlm,
  title={Spatialvlm: Endowing vision-language models with spatial reasoning capabilities},
  author={Chen, Boyuan and Xu, Zhuo and Kirmani, Sean and Ichter, Brain and Sadigh, Dorsa and Guibas, Leonidas and Xia, Fei},
  booktitle=CVPR,
  year={2024}
}

@inproceedings{kamath2023s,
  title={What’s “up” with vision-language models? investigating their struggle with spatial reasoning},
  author={Kamath, Amita and Hessel, Jack and Chang, Kai-Wei},
  booktitle={Proceedings of the 2023 Conference on Empirical Methods in Natural Language Processing},
  year={2023}
}

@misc{llama4, 
  title        = {The Llama 4 herd: The beginning of a new era of natively multimodal AI innovation},
  author={Meta AI},
  url = {https://ai.meta.com/blog/llama-4-multimodal-intelligence/},
  year         = {2025}
}

@inproceedings{du2026motionsight,
  title={Motionsight: Boosting fine-grained motion understanding in multimodal llms},
  author={Du, Yipeng and Fan, Tiehan and Nan, Kepan and Xie, Rui and Zhou, Penghao and Li, Xiang and Yang, Jian and Yang, Zhenheng and Tai, Ying},
  booktitle=ICLR,
  volume={2026},
  year={2026}
}

@article{tu2026favor,
  title={Favor-bench: A comprehensive benchmark for fine-grained video motion understanding},
  author={Tu, Chongjun and Zhang, Lin and Ye, Peng and Zeng, Xianfang and Cheng, Wei and Yu, Gang and Chen, Tao and others},
  journal=NIPS,
  year={2026}
}

@inproceedings{yue2024mmmu,
  title     = {{MMMU}: A Massive Multi-discipline Multimodal Understanding and Reasoning Benchmark for Expert {AGI}},
  author    = {Yue, Xiang and Ni, Yuansheng and Zhang, Kai and
               Zheng, Tianyu and Liu, Ruoqi and Zhang, Ge and
               Stevens, Samuel and Jiang, Dongfu and Ren, Weiming and
               Sun, Yuxuan and Wei, Cong and Yu, Botao and
               Yuan, Ruibin and Sun, Renliang and Yin, Ming and
               Zheng, Boyuan and Yang, Zhenzhu and Liu, Yibo and
               Huang, Wenhao and Sun, Huan and Su, Yu and Chen, Wenhu},
  booktitle = CVPR,
  year      = {2024}
}

@inproceedings{hu2026videommmu,
  title     = {{Video-MMMU}: Evaluating Knowledge Acquisition from Multidisciplinary Professional Videos},
  author    = {Hu, Kairui and Wu, Penghao and Pu, Fanyi and
               Xiao, Wang and Yue, Xiang and Li, Bo and
               Zhang, Yuanhan and Liu, Ziwei},
  booktitle = {Proceedings of the 64th Annual Meeting of the Association for Computational Linguistics (Volume 1: Long Papers)},
  year      = {2026},
}

@article{dewangan2022figlib,
  title={FIgLib \& SmokeyNet: Dataset and deep learning model for real-time wildland fire smoke detection},
  author={Dewangan, Anshuman and Pande, Yash and Braun, Hans-Werner and Vernon, Frank and Perez, Ismael and Altintas, Ilkay and Cottrell, Garrison W and Nguyen, Mai H},
  journal={Remote Sensing},
  volume={14},
  number={4},
  pages={1007},
  year={2022},
  publisher={MDPI}
}

@inproceedings{xu2022finediving,
  title={Finediving: A fine-grained dataset for procedure-aware action quality assessment},
  author={Xu, Jinglin and Rao, Yongming and Yu, Xumin and Chen, Guangyi and Zhou, Jie and Lu, Jiwen},
  booktitle=CVPR,
  pages={2939--2948},
  year={2022},
  organization={IEEE}
}

@inproceedings{doughty2018s,
  title={Who's better? who's best? pairwise deep ranking for skill determination},
  author={Doughty, Hazel and Damen, Dima and Mayol-Cuevas, Walterio},
  booktitle={2018 IEEE/CVF Conference on Computer Vision and Pattern Recognition},
  pages={6057--6066},
  year={2018},
  organization={IEEE}
}

@article{ning2025video,
  title={Video-bench: A comprehensive benchmark and toolkit for evaluating video-based large language models},
  author={Ning, Munan and Zhu, Bin and Xie, Yujia and Lin, Bin and Cui, Jiaxi and Yuan, Lu and Chen, Dongdong and Yuan, Li},
  journal={Computational Visual Media},
  year={2025},
  publisher={TUP}
}

@inproceedings{chen2024internvl,
  title={Internvl: Scaling up vision foundation models and aligning for generic visual-linguistic tasks},
  author={Chen, Zhe and Wu, Jiannan and Wang, Wenhai and Su, Weijie and Chen, Guo and Xing, Sen and Zhong, Muyan and Zhang, Qinglong and Zhu, Xizhou and Lu, Lewei and others},
  booktitle={Proceedings of the IEEE/CVF Conference on Computer Vision and Pattern Recognition},
  pages={24185--24198},
  year={2024}
}

@article{wang2025internvl3_5,
  title={InternVL3.5: Advancing Open-Source Multimodal Models in Versatility, Reasoning, and Efficiency},
  author={Wang, Weiyun and Gao, Zhangwei and Gu, Lixin and Pu, Hengjun and Cui, Long and Wei, Xingguang and Liu, Zhaoyang and Jing, Linglin and Ye, Shenglong and Shao, Jie and others},
  journal={arXiv preprint arXiv:2508.18265},
  year={2025}
}

@inproceedings{radford2021clip,
  title     = {Learning Transferable Visual Models From Natural Language Supervision},
  author    = {Radford, Alec and Kim, Jong Wook and Hallacy, Chris and
               Ramesh, Aditya and Goh, Gabriel and Agarwal, Sandhini and
               Sastry, Girish and Askell, Amanda and Mishkin, Pamela and
               Clark, Jack and Krueger, Gretchen and Sutskever, Ilya},
  booktitle =  ICML,
  pages     = {8748--8763},
  year      = {2021}
}

@inproceedings{li2022blip,
  title     = {{BLIP}: Bootstrapping Language-Image Pre-training for
               Unified Vision-Language Understanding and Generation},
  author    = {Li, Junnan and Li, Dongxu and Xiong, Caiming and Hoi, Steven},
  booktitle = ICML,
  year      = {2022}
}

@inproceedings{liu2023llava,
  title     = {Visual Instruction Tuning},
  author    = {Liu, Haotian and Li, Chunyuan and Wu, Qingyang and Lee, Yong Jae},
  booktitle = NIPS,
  year      = {2023}
}

@inproceedings{li2023blip2,
  title     = {{BLIP}-2: Bootstrapping Language-Image Pre-training with
               Frozen Image Encoders and Large Language Models},
  author    = {Li, Junnan and Li, Dongxu and Savarese, Silvio and Hoi, Steven},
  booktitle = ICML,
  year      = {2023}
}

@article{zhang2025videollama,
  title={Videollama 3: Frontier multimodal foundation models for image and video understanding},
  author={Zhang, Boqiang and Li, Kehan and Cheng, Zesen and Hu, Zhiqiang and Yuan, Yuqian and Chen, Guanzheng and Leng, Sicong and Jiang, Yuming and Zhang, Hang and Li, Xin and others},
  journal={arXiv preprint arXiv:2501.13106},
  year={2025}
}

@article{zhu2025internvl3,
  title={Internvl3: Exploring advanced training and test-time recipes for open-source multimodal models},
  author={Zhu, Jinguo and Wang, Weiyun and Chen, Zhe and Liu, Zhaoyang and Ye, Shenglong and Gu, Lixin and Tian, Hao and Duan, Yuchen and Su, Weijie and Shao, Jie and others},
  journal={arXiv preprint arXiv:2504.10479},
  year={2025}
}

@misc{google2026gemini31pro,
  author       = {{Google DeepMind}},
  title        = {{Gemini 3.1 Pro}: Model Card},
  year         = {2026},
  month        = feb,
  howpublished = {\url{https://deepmind.google/models/model-cards/gemini-3-1-pro/}}
}

@article{singh2025openai,
  title={Openai gpt-5 system card},
  author={Singh, Aaditya and Fry, Adam and Perelman, Adam and Tart, Adam and Ganesh, Adi and El-Kishky, Ahmed and McLaughlin, Aidan and Low, Aiden and Ostrow, AJ and Ananthram, Akhila and others},
  journal={arXiv preprint arXiv:2601.03267},
  year={2025}
}

@misc{qwen35blog,
    title = {Qwen3.5: Towards Native Multimodal Agents},
    url = {https://qwen.ai/blog?id=qwen3.5},
    author = {Qwen Team},
    month = {February},
    year = {2026}
}

@article{bai2025qwen3,
  title={Qwen3-vl technical report},
  author={Bai, Shuai and Cai, Yuxuan and Chen, Ruizhe and Chen, Keqin and Chen, Xionghui and Cheng, Zesen and Deng, Lianghao and Ding, Wei and Gao, Chang and Ge, Chunjiang and others},
  journal={arXiv preprint arXiv:2511.21631},
  year={2025}
}

@inproceedings{sener2022assembly101,
    title = {Assembly101: A Large-Scale Multi-View Video Dataset for Understanding Procedural Activities},
    author = {F. Sener and D. Chatterjee and D. Shelepov and K. He and D. Singhania and R. Wang and A. Yao},
    booktitle=CVPR,
    year={2022},
}

@misc{yang2025egolifeegocentriclifeassistant,
      title={EgoLife: Towards Egocentric Life Assistant}, 
      author={Jingkang Yang and Shuai Liu and Hongming Guo and Yuhao Dong and Xiamengwei Zhang and Sicheng Zhang and Pengyun Wang and Zitang Zhou and Binzhu Xie and Ziyue Wang and Bei Ouyang and Zhengyu Lin and Marco Cominelli and Zhongang Cai and Yuanhan Zhang and Peiyuan Zhang and Fangzhou Hong and Joerg Widmer and Francesco Gringoli and Lei Yang and Bo Li and Ziwei Liu},
      year={2025},
      eprint={2503.03803},
      archivePrefix={arXiv},
      primaryClass={cs.CV},
      url={https://arxiv.org/abs/2503.03803}, 
}

@inproceedings{perrett2025hd,
  title={Hd-epic: A highly-detailed egocentric video dataset},
  author={Perrett, Toby and Darkhalil, Ahmad and Sinha, Saptarshi and Emara, Omar and Pollard, Sam and Parida, Kranti Kumar and Liu, Kaiting and Gatti, Prajwal and Bansal, Siddhant and Flanagan, Kevin and others},
  booktitle=CVPR,
  pages={23901--23913},
  year={2025},
  organization={IEEE}
}

@article{khazatsky2024droid,
    title   = {DROID: A Large-Scale In-The-Wild Robot Manipulation Dataset},
    author  = {Alexander Khazatsky and Karl Pertsch and Suraj Nair and Ashwin Balakrishna and Sudeep Dasari and Siddharth Karamcheti and Soroush Nasiriany and Mohan Kumar Srirama and Lawrence Yunliang Chen and Kirsty Ellis and Peter David Fagan and Joey Hejna and Masha Itkina and Marion Lepert and Yecheng Jason Ma and Patrick Tree Miller and Jimmy Wu and Suneel Belkhale and Shivin Dass and Huy Ha and Arhan Jain and Abraham Lee and Youngwoon Lee and Marius Memmel and Sungjae Park and Ilija Radosavovic and Kaiyuan Wang and Albert Zhan and Kevin Black and Cheng Chi and Kyle Beltran Hatch and Shan Lin and Jingpei Lu and Jean Mercat and Abdul Rehman and Pannag R Sanketi and Archit Sharma and Cody Simpson and Quan Vuong and Homer Rich Walke and Blake Wulfe and Ted Xiao and Jonathan Heewon Yang and Arefeh Yavary and Tony Z. Zhao and Christopher Agia and Rohan Baijal and Mateo Guaman Castro and Daphne Chen and Qiuyu Chen and Trinity Chung and Jaimyn Drake and Ethan Paul Foster and Jensen Gao and Vitor Guizilini and David Antonio Herrera and Minho Heo and Kyle Hsu and Jiaheng Hu and Muhammad Zubair Irshad and Donovon Jackson and Charlotte Le and Yunshuang Li and Kevin Lin and Roy Lin and Zehan Ma and Abhiram Maddukuri and Suvir Mirchandani and Daniel Morton and Tony Nguyen and Abigail O'Neill and Rosario Scalise and Derick Seale and Victor Son and Stephen Tian and Emi Tran and Andrew E. Wang and Yilin Wu and Annie Xie and Jingyun Yang and Patrick Yin and Yunchu Zhang and Osbert Bastani and Glen Berseth and Jeannette Bohg and Ken Goldberg and Abhinav Gupta and Abhishek Gupta and Dinesh Jayaraman and Joseph J Lim and Jitendra Malik and Roberto Martín-Martín and Subramanian Ramamoorthy and Dorsa Sadigh and Shuran Song and Jiajun Wu and Michael C. Yip and Yuke Zhu and Thomas Kollar and Sergey Levine and Chelsea Finn},
    year    = {2024},
    journal = {RSS},
}

@article{kay2017kinetics,
  title={The kinetics human action video dataset},
  author={Kay, Will and Carreira, Joao and Simonyan, Karen and Zhang, Brian and Hillier, Chloe and Vijayanarasimhan, Sudheendra and Viola, Fabio and Green, Tim and Back, Trevor and Natsev, Paul and others},
  journal={arXiv preprint arXiv:1705.06950},
  year={2017}
}

@inproceedings{park2019robust,
  title     = {Robust Change Captioning},
  author    = {Park, Dong Huk and Darrell, Trevor and Rohrbach, Anna},
  booktitle = ICCV,
  year      = {2019}
}

@inproceedings{hosseinzadeh2021image,
  title     = {Image Change Captioning by Learning From an Auxiliary Task},
  author    = {Hosseinzadeh, Mehrdad and Wang, Yang},
  booktitle =CVPR,
  pages     = {2725--2734},
  year      = {2021}
}

@inproceedings{xue2025progress,
  title     = {Progress-Aware Video Frame Captioning},
  author    = {Xue, Zihui and An, Joungbin and Yang, Xitong and Grauman, Kristen},
  booktitle =CVPR,
  pages     = {13639--13650},
  year      = {2025}
}

@article{li2026ma,
  title={Ma-bench: Towards fine-grained micro-action understanding},
  author={Li, Kun and Gu, Jihao and Wang, Fei and Wu, Zhiliang and Fan, Hehe and Guo, Dan},
  journal={arXiv preprint arXiv:2603.26586},
  year={2026}
}

@inproceedings{jang2017tgif,
  title={Tgif-qa: Toward spatio-temporal reasoning in visual question answering},
  author={Jang, Yunseok and Song, Yale and Yu, Youngjae and Kim, Youngjin and Kim, Gunhee},
  booktitle=CVPR,
  pages={1359--1367},
  year={2017},
  organization={IEEE}
}

@article{lin2026towards,
  title={Towards understanding camera motions in any video},
  author={Lin, Zhiqiu and Cen, Siyuan and Jiang, Daniel and Karhade, Jay and Wang, Hewei and Mitra, Chancharik and Ling, Yu Tong Tiffany and Huang, Yuhan and Zawar, Rushikesh and Bai, Xue and others},
  journal=NIPS,
  volume={38},
  year={2026}
}

@inproceedings{wang2025lvbench,
  title={Lvbench: An extreme long video understanding benchmark},
  author={Wang, Weihan and He, Zehai and Hong, Wenyi and Cheng, Yean and Zhang, Xiaohan and Qi, Ji and Ding, Ming and Gu, Xiaotao and Huang, Shiyu and Xu, Bin and others},
  booktitle={2025 IEEE/CVF International Conference on Computer Vision (ICCV)},
  pages={22958--22967},
  year={2025},
  organization={IEEE}
}

@inproceedings{fu2025video,
  title={Video-mme: The first-ever comprehensive evaluation benchmark of multi-modal llms in video analysis},
  author={Fu, Chaoyou and Dai, Yuhan and Luo, Yongdong and Li, Lei and Ren, Shuhuai and Zhang, Renrui and Wang, Zihan and Zhou, Chenyu and Shen, Yunhang and Zhang, Mengdan and others},
  booktitle={2025 IEEE/CVF Conference on Computer Vision and Pattern Recognition (CVPR)},
  pages={24108--24118},
  year={2025},
  organization={IEEE}
}

@inproceedings{hong2025motionbench,
  title={Motionbench: Benchmarking and improving fine-grained video motion understanding for vision language models},
  author={Hong, Wenyi and Cheng, Yean and Yang, Zhuoyi and Wang, Weihan and Wang, Lefan and Gu, Xiaotao and Huang, Shiyu and Dong, Yuxiao and Tang, Jie},
  booktitle={2025 IEEE/CVF Conference on Computer Vision and Pattern Recognition (CVPR)},
  pages={8450--8460},
  year={2025},
  organization={IEEE}
}

@inproceedings{li2024mvbench,
  title={Mvbench: A comprehensive multi-modal video understanding benchmark},
  author={Li, Kunchang and Wang, Yali and He, Yinan and Li, Yizhuo and Wang, Yi and Liu, Yi and Wang, Zun and Xu, Jilan and Chen, Guo and Luo, Ping and others},
  booktitle={Proceedings of the IEEE/CVF conference on computer vision and pattern recognition},
  pages={22195--22206},
  year={2024}
}

@article{cai2024temporalbench,
    title={TemporalBench: Towards Fine-grained Temporal Understanding for Multimodal Video Models},
    author={Cai, Mu and Tan, Reuben and Zhang, Jianrui and Zou, Bocheng and Zhang, Kai and Yao, Feng and Zhu, Fangrui and Gu, Jing and Zhong, Yiwu and Shang, Yuzhang and Dou, Yao and Park, Jaden and Gao, Jianfeng and Lee, Yong Jae and Yang, Jianwei},
    journal={arXiv preprint arXiv:2410.10818},
    year={2024}
  }

@inproceedings{liu-etal-2024-tempcompass,
    title = "{T}emp{C}ompass: Do Video {LLM}s Really Understand Videos?",
    author = "Liu, Yuanxin  and
      Li, Shicheng  and
      Liu, Yi  and
      Wang, Yuxiang  and
      Ren, Shuhuai  and
      Li, Lei  and
      Chen, Sishuo  and
      Sun, Xu  and
      Hou, Lu",
    editor = "Ku, Lun-Wei  and
      Martins, Andre  and
      Srikumar, Vivek",
    booktitle = "Findings of the {A}ssociation for {C}omputational {L}inguistics: {ACL} 2024",
    month = aug,
    year = "2024",
    address = "Bangkok, Thailand",
    publisher = "Association for Computational Linguistics",
    url = "https://aclanthology.org/2024.findings-acl.517/",
    doi = "10.18653/v1/2024.findings-acl.517",
    pages = "8731--8772"
}

@article{guo2024benchmarking,
  title={Benchmarking Micro-action Recognition: Dataset, Methods, and Applications},
  author={Guo, Dan and Li, Kun and Hu, Bin and Zhang, Yan and Wang, Meng},
  journal={IEEE Transactions on Circuits and Systems for Video Technology},
  year={2024},
  volume={34},
  number={7},
  pages={6238-6252}
}

@INPROCEEDINGS{mmad,
  author={Li, Kun and Liu, Pengyu and Guo, Dan and Wang, Fei and Wu, Zhiliang and Fan, Hehe and Wang, Meng},
  booktitle={2025 IEEE/CVF International Conference on Computer Vision (ICCV)}, 
  title={MMAD: Multi-Label Micro-Action Detection in Videos}, 
  year={2025},
  volume={},
  number={},
  pages={13225-13236},
  doi={10.1109/ICCV51701.2025.01229}}

@misc{hao2026newmultidomainbenchmarkmicroaction,
  title={A New Multi-Domain Benchmark for Micro-Action Recognition and Detection},
  author={Hao, Yanbin and Liu, Pengyu and Wei, Xing and Yang, Xun and Guo, Dan and Wang, Meng},
  year={2026},
  eprint={2606.14096},
  archivePrefix={arXiv},
  primaryClass={cs.CV},
  url={https://arxiv.org/abs/2606.14096}
}
}

\clearpage
\setcounter{page}{1}

\renewcommand{\thesection}{\Alph{section}}
\renewcommand{\thetable}{\Alph{table}}
\renewcommand{\thefigure}{\Alph{figure}}
\setcounter{section}{0}
\setcounter{figure}{0}
\setcounter{table}{0}
\setcounter{page}{1}
\maketitlesupplementary

\begin{table}[t]
\centering
\caption{Number of videos and the source of videos in \ours.}
\label{tab:video_domains}
 \setlength{\tabcolsep}{2pt}
\scriptsize
\begin{tabular}{lccccc}
\toprule
Domain & \# Videos &\# QA Pairs&  Avg. Sec. & Video Source\\
\midrule
Manga   & 972 &  323 & 0.31 & Gemini\\
Nature & 242&705 & 0.35 & Gemini\\
Egocentric & 260 & 616 &0.25 & 
\makecell[c]{
    HD-Epic~\cite{perrett2025hd},
    Egolife~\cite{yang2025egolifeegocentriclifeassistant},\\
    Assembly~\cite{sener2022assembly101}
}\\

Sports         & 266 &785&0.28 & Internet\\
Human Activity& 623 & 1491 &0.26 & Kinetics~\cite{kay2017kinetics}  \\
Animal         & 477 & 1071 &0.29 & Internet\\
Robot & 598 & 1521 &0.28 & Droid~\cite{khazatsky2024droid}\\ 
\bottomrule
\end{tabular}
\end{table}
\section{Details about Dataset}
\subsection{Details of Video Collection}\label{sec:video_collection}
\ours groups its source videos by visual domain.
Table~\ref{tab:video_domains} lists the number of videos and QA pairs in each group. Note that Table~\ref{tab:video_domains} lists the number of videos that are included in the final QA pair annotations. Some videos are excluded due to the poor quality of QA annotation or change description annotations. This explains the discrepancy between the number of videos for annotation target and videos included in the annotations in Table~\ref{tab:video_domains}.

\paragraph{Human activity.}
We use general human activity videos from the validation split of Kinetics-700~\cite{kay2017kinetics}.
To cover a wide range of actions, we sample one video per action class. 

\paragraph{Egocentric.}
We collect first-person videos from three datasets:
daily-life recordings from EgoLife~\cite{yang2025egolifeegocentriclifeassistant},
kitchen activities from HD-EPIC~\cite{perrett2025hd},
and assembly tasks from Assembly101~\cite{sener2022assembly101}.
To cover diverse wearers and environments, we sample videos from all six participants
across all seven days of EgoLife and from all nine participants of HD-EPIC.
For Assembly101, we use the half-resolution monochrome recordings
from its head-mounted cameras.

\paragraph{Robot.}
We use robot manipulation videos from DROID~\cite{khazatsky2024droid},
covering both its wrist camera and its two exterior cameras. We randomly sample the videos to annotate.

\paragraph{Animal.}
We build a list of 700 animal species from iNaturalist, ranked by the number of observations.
The list covers six taxonomic classes:
150 mammals, 150 birds, 150 insects, 120 ray-finned fishes, 80 reptiles, and 50 amphibians.
For each species, we query the Pexels video search API with its common name
and download the top-ranked video at the highest available resolution.
All videos are distributed under the Pexels License.

\paragraph{Sports.}
We collect sports videos from Wikimedia Commons and YouTube,
covering sports such as climbing, athletics, swimming, cricket, tennis, and diving.
We search both platforms with keywords for 54 sport categories
and keep only openly licensed videos.

\paragraph{Manga and Nature.}
We use Gemini (veo-3.1-lite-generate-preview) to generate short videos, each depicting a single motion.
The Manga group shows manga-style characters and objects, such as a character turning its face or a leaf swaying. We set the subject as a human, a human hand, animals, insects, or plants. 
The Nature group shows natural phenomena,
such as waves, ice sheets, and a candle flame. 
The prompts were designed around simple, gradual changes. Each prompt focuses on one natural subject and one clear motion, so the change reads as a continuous event rather than a collection of unrelated actions. The subjects were chosen to cover varied natural forms: a flower, a droplet, a cloud, a flame, and a sand dune. The change types explore different kinds of motion: growing or shrinking, moving or rotating, joining or splitting, appearing or disappearing, and changing color. Example prompts of each domain are shown below.

\begin{promptbox}{Prompt for Manga-style Video Generation}
A manga-style animated video of a cat leaping across the frame with exaggerated motion trails. Bold black ink outlines, screentone shading, cel-shaded colors, dynamic speed lines, dramatic panel-like composition. Camera: low-angle tracking shot. Mood: playful action. No readable text, no speech bubbles.
\end{promptbox}

\begin{promptbox}{Prompt for Natural Video Generation}
A droplet gradually grows, develops, or becomes more prominent.
\end{promptbox}

\section{Experimental Details}

\noindent\textbf{Prompts.} We present the prompt used for our inference for horizontally concatenated images and videos, respectively. 
\begin{promptbox}{System prompt for inference in horizontally concatenated images}
You are shown an image which concatenates two frames clipped from a video. The left one is the earlier frame, and the right one is the later frame. Answer the following question, which asks about a subject's transition between frames. The subject is surrounded by the red box for clarification. {question} Choices: {choices}
\end{promptbox}

\begin{promptbox}{System prompt for inference in videos}
You are answering a multiple-choice visual question about a subject's transition across this video clip (from the first frame to the last frame). The frames are provided in playback order. Reply with exactly one letter: A, B, C, or D. Do not include any explanation or other text.
\end{promptbox}

\section{Additional Results}

\noindent\textbf{Detailed results on the FPS.} Table~\ref{tab:fps_ablation} shows the results of varying FPS using Qwen-3.5 27B. Increasing FPS from 8 seems to slightly improve the overall performance, while the change is incremental. 
This result concludes that the poor performance in video inference is not due to the lack of tuning FPS. 

\begin{figure}[t]
    \centering
\includegraphics[width=0.5\textwidth]{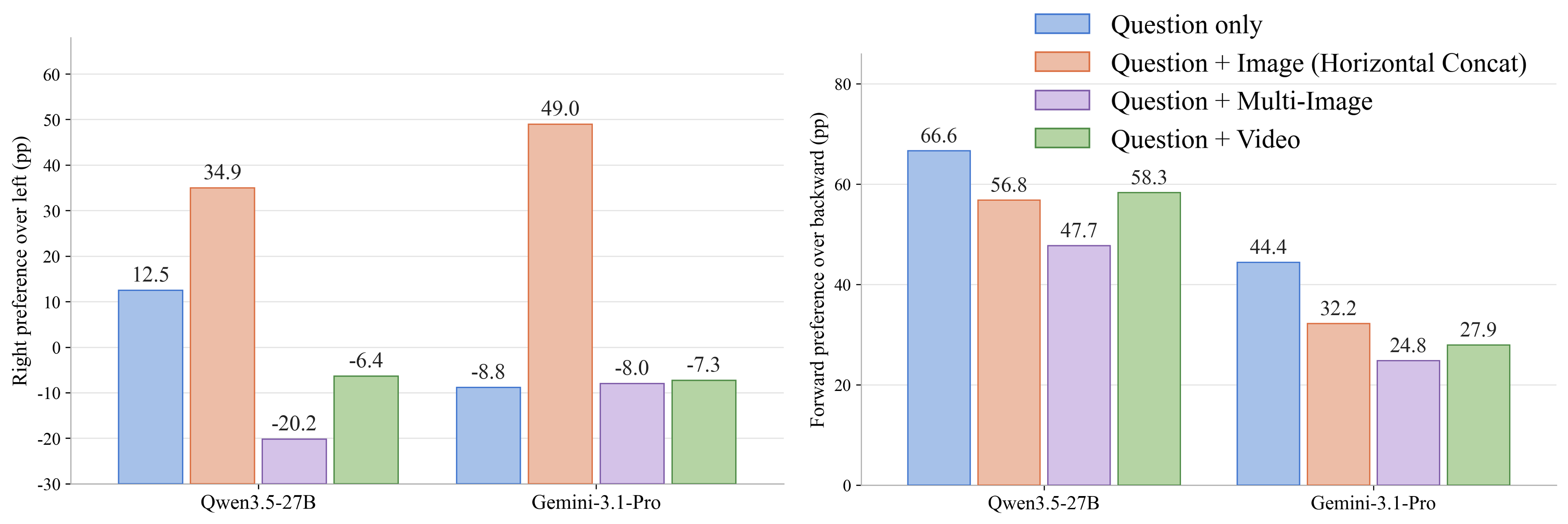}   
    \caption{\textbf{Analysis of the directional words preference.} }
    \label{fig:preference_full}
\end{figure}

\noindent\textbf{More results of the directional words preference.} 
In Table~\ref{fig:preference_full}, we report results for the multi-image input format, in which the start and end frames are provided as separate images. In the \textit{Right vs. Left} comparison, the directional preference reversed, favoring \textit{left} over \textit{right}. In the \textit{Forward vs. Backward} comparison, the preference for \textit{forward} persisted, although it was slightly weaker. These findings further support our conclusion that directional preferences depend on the input format.

\begin{table}[t]
    \centering
    \caption{
        Effect of video frame rate on VideoDelta paired accuracy (Both).
        All values are percentages. Avg.\ is the unweighted mean across domains.
    }
    \label{tab:fps_ablation}
    \small
    \setlength{\tabcolsep}{4pt}
    \resizebox{\columnwidth}{!}{%
        \begin{tabular}{@{}rccccccc|c@{}}
            \toprule
            FPS & Egocentric & Sports & Kinetics & Animal
                & Robot & Manga & Nature & Avg. \\
            \midrule
             8 & 37.0 & 39.5 & 37.9 & 33.9
               & \textbf{20.1} & 47.6 & \textbf{25.3} & 34.5 \\
            16 & \textbf{44.3} & 40.8 & 39.5 & 35.8
               & 19.7 & 51.2 & 24.7 & 36.6 \\
            32 & 42.9 & \textbf{41.3} & \textbf{41.6} & \textbf{37.0}
               & 18.7 & \textbf{53.6} & 24.0 & \textbf{37.0} \\
               64 &39.3 & 38.8 & 39.0 & 34.5&15.1&52.5&23.7&34.7\\
            \bottomrule
        \end{tabular}%
    }
\end{table}

\begin{table}[t]
    \centering
    \caption{
        Effect of image input format on VideoDelta accuracy.
        The two frames are concatenated side by side into a single
        image or provided as two separate images.
        Chron.\ and Rev.\ denote chronological and reverse accuracy.
        Both is the percentage of question pairs answered correctly
        in both directions. All values are percentages.
    }
    \label{tab:image_input_format}
    \small
    \setlength{\tabcolsep}{4pt}
    \begin{tabular}{@{}llccc@{}}
        \toprule
        Model & Input format & Chron. & Rev. & Both \\
        \midrule
        \multirow{2}{*}{Qwen-3}
            & Horizontal concat. & 71.9 & 55.6 & 40.7 \\
            & Multi-image        & 67.1 & 51.9 & 38.4 \\
        \midrule
        \multirow{2}{*}{Qwen-3.5}
            & Horizontal concat. & 77.4 & 61.3 & 50.3 \\
            & Multi-image        & 76.4 & 60.4 & 49.8 \\
        \midrule
        \multirow{2}{*}{Gemini-3-Pro}
            & Horizontal concat. & 80.3 & 67.0 & 57.6 \\
            & Multi-image        & 74.5 & 65.0 & 55.4 \\
        \bottomrule
    \end{tabular}
\end{table}

\noindent\textbf{Multi-image inputs.} Table~\ref{tab:image_input_format} compares the image input format: horizontally concatenating two images and using multi-image input mode. The results show that horizontal concatenation yields slightly better accuracy in all three models.

\begin{figure}[t]
    \centering
    \begin{subfigure}[t]{0.49\linewidth}
        \centering
        \includegraphics[width=\linewidth]{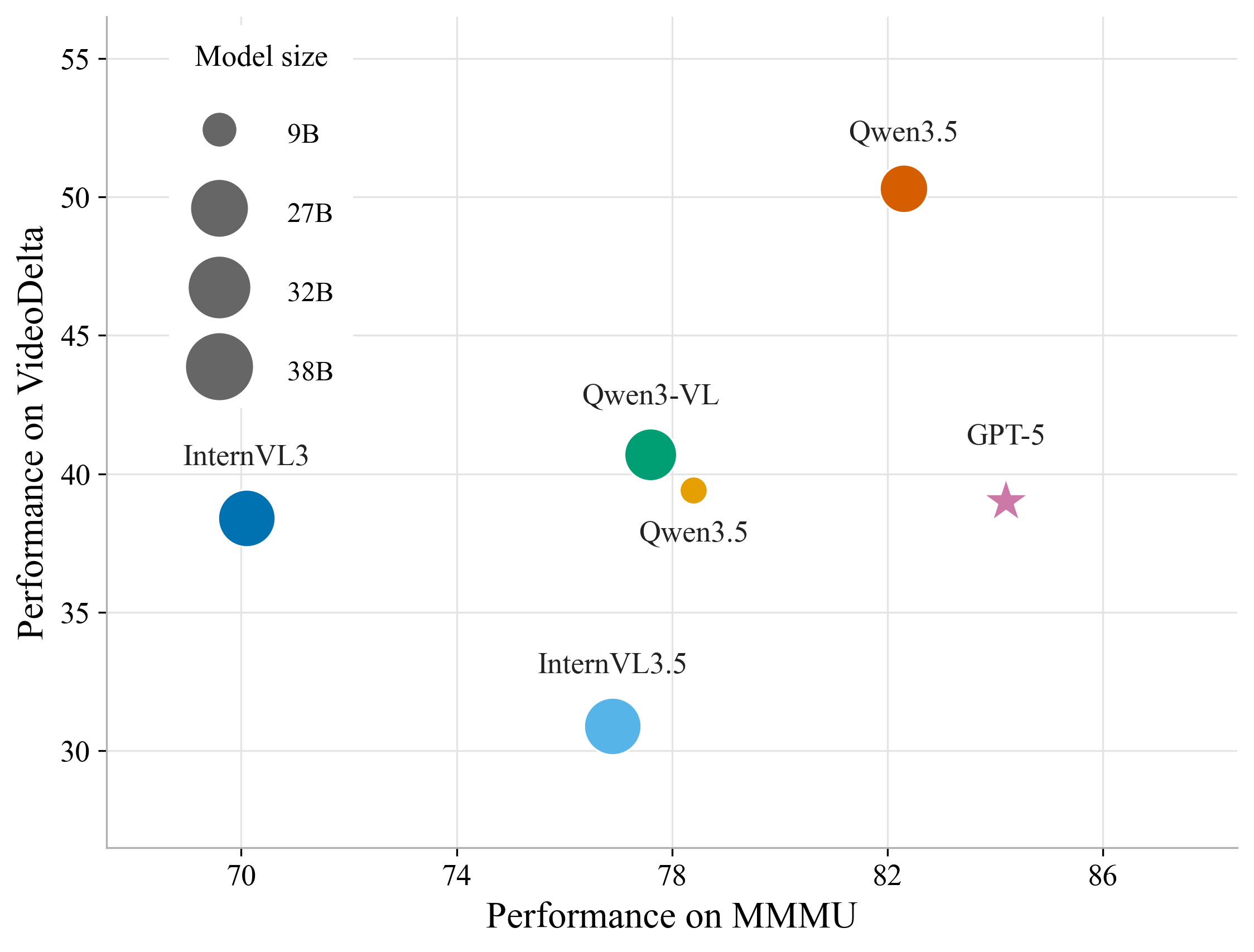}
        \label{fig:graph1}
    \end{subfigure}
    \hfill
    \begin{subfigure}[t]{0.49\linewidth}
        \centering
        \includegraphics[width=\linewidth]{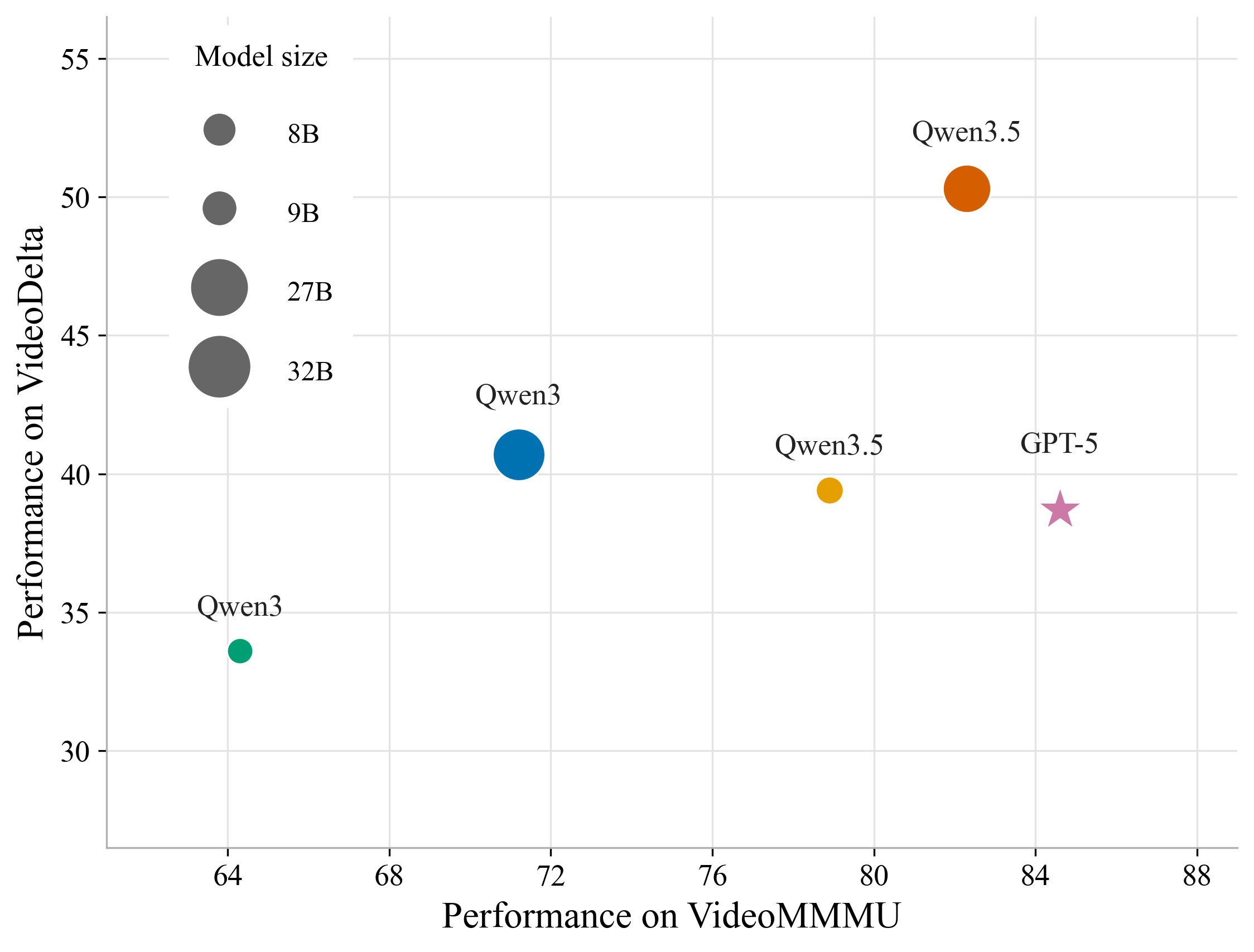}
        \label{fig:graph2}
    \end{subfigure}
    \caption{Left: MMMU~\cite{yue2024mmmu} vs. \ours. Right: Video-MMMU~\cite{hu2026videommmu} vs. \ours.}
    \label{fig:mmmu_videommmu_vs_ours}
\end{figure}

\noindent\textbf{Comparison with other benchmarks.} Figure~\ref{fig:mmmu_videommmu_vs_ours} compares the performance on other vision-language benchmarks and \ours. The comparison indicates that strong performance on the general vision-language task does not necessarily ensure strong performance on \ours as indicated by the results of GPT-5. 

\begin{figure*}[tp]
    \centering
  \includegraphics[width=0.95\textwidth]{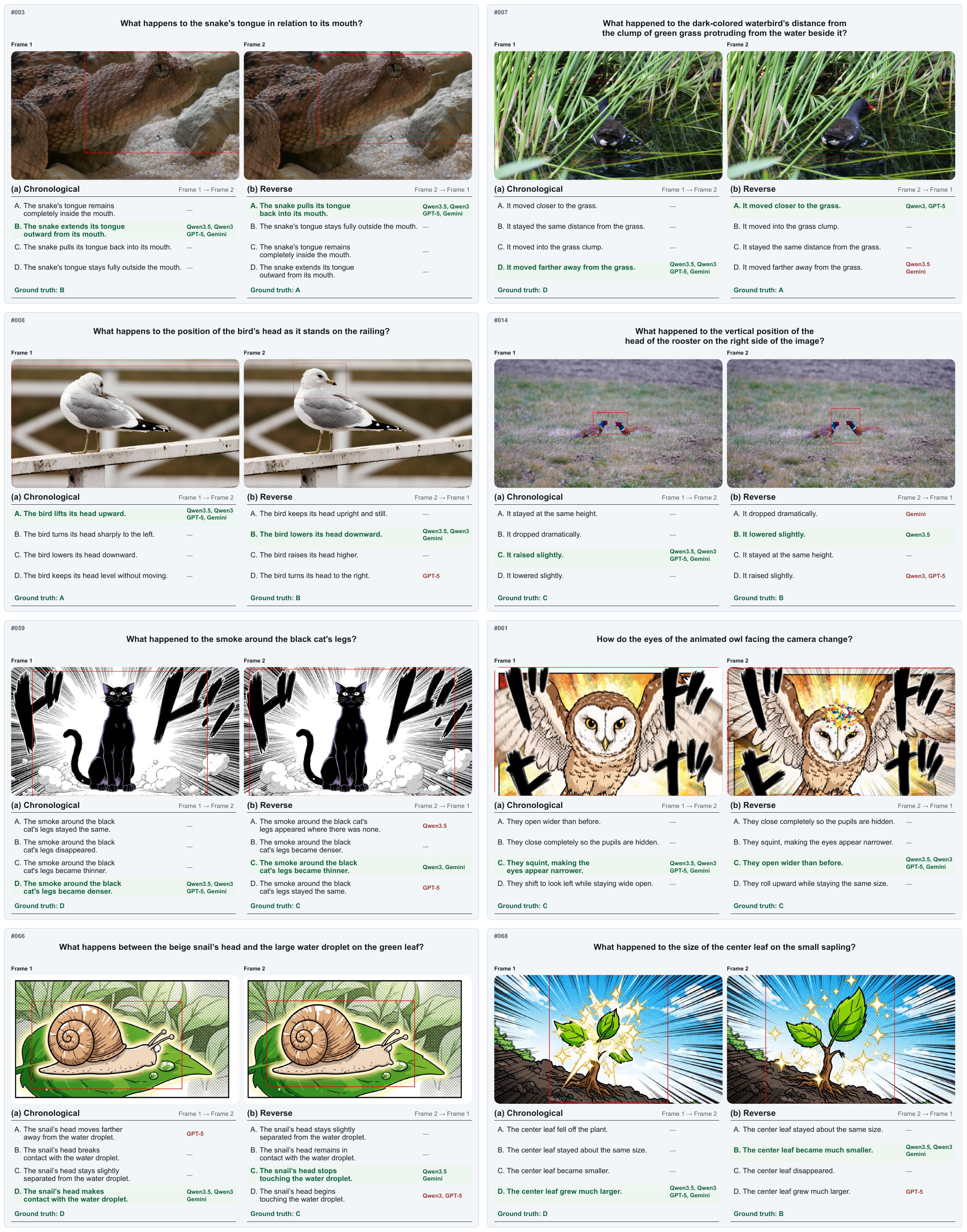}
    \caption{Examples of QA responses from Animal and Manga groups.
    }
    \label{fig:ex_example1}
\end{figure*}
\begin{figure*}[tp]
    \centering
  \includegraphics[width=0.95\textwidth]{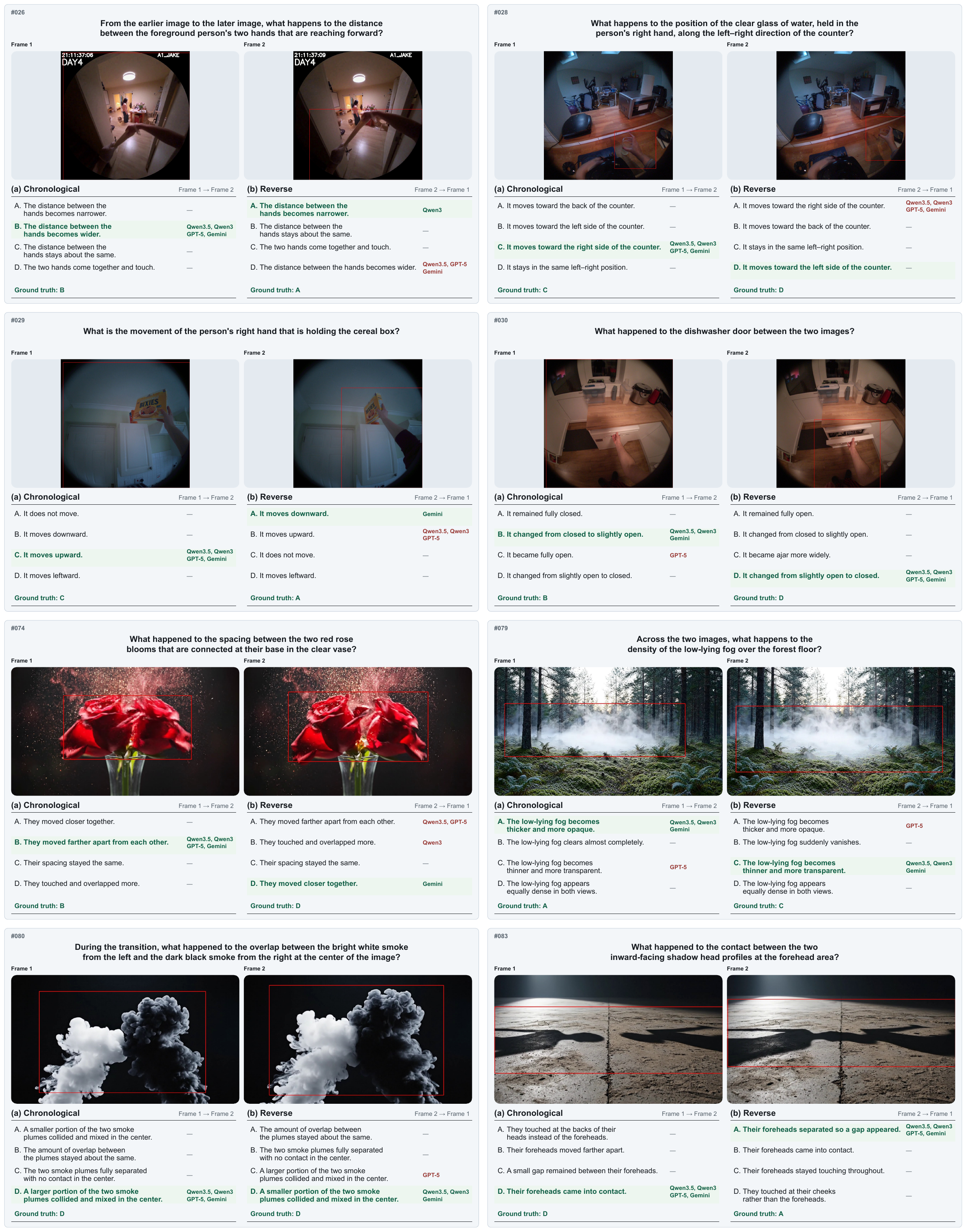}
    \caption{
       Examples of QA responses from Egocentric and Nature groups.
    }
    \label{fig:ex_example2}
\end{figure*}
\noindent\textbf{More QA examples.} Figure~\ref{fig:ex_example1} and \ref{fig:ex_example2} present more question-answering examples in \ours. 

\end{document}